\documentclass{article}
\usepackage{iclr2027_conference,times}
\usepackage{amsmath,amssymb,booktabs,tabularx,array,multirow}
\usepackage{xcolor,graphicx,float}
\usepackage{colortbl}
\definecolor{scholarblue}{rgb}{0.21,0.49,0.74}
\definecolor{appendixred}{RGB}{255,0,0}
\usepackage[
  colorlinks=true,
  citecolor=scholarblue,
  linkcolor=black,
  urlcolor=scholarblue
]{hyperref}
\usepackage[section]{placeins}
\usepackage{url}

\title{\centering ReWAM: A Unified Framework for\\Representation-Centric Analysis of\\World-Action Modeling\par\vspace{-7pt}}
\iclrfinalcopy
\newcommand{\projectpage}{\url{https://wswdx.github.io/ReWAM/}}
\author{%
  \makebox[\dimexpr\textwidth-2\tabcolsep\relax][c]{%
  \begin{tabular}[t]{@{}c@{}}
    Dongxu Wei\textsuperscript{1,2}\quad
    Minqing Huang\textsuperscript{2}\quad
    Tingguang Zhou\textsuperscript{2}\quad
    Hangning Zhou\textsuperscript{2\textdagger}\\[1pt]
    Feiyang Tan\textsuperscript{2}\quad
    Mu Yang\textsuperscript{2}\quad
    Peidong Liu\textsuperscript{1}\thanks{Corresponding Author.\quad
      \textsuperscript{\textdagger}\,Project Lead.}\\[3pt]
    \normalfont\textsuperscript{1}Westlake University\quad
    \textsuperscript{2}Afari Intelligent Drive\\[3pt]
    \normalfont\textbf{Project Page}\enspace \projectpage
  \end{tabular}}%
}
\hypersetup{
  pdftitle={ReWAM: A Unified Framework for Representation-Centric Analysis of World-Action Modeling},
  pdfauthor={Dongxu Wei, Minqing Huang, Tingguang Zhou, Hangning Zhou, Feiyang Tan, Mu Yang, Peidong Liu}
}

\newcommand{\appref}[1]{Appendix~\hyperref[#1]{\textcolor{appendixred}{\ref*{#1}}}}
\newcommand{\apprefs}[2]{Appendices~\hyperref[#1]{\textcolor{appendixred}{\ref*{#1}}} and~\hyperref[#2]{\textcolor{appendixred}{\ref*{#2}}}}
\newcommand{\fignum}[2][]{\hyperref[#2]{\textcolor{appendixred}{\ref*{#2}#1}}}
\newcommand{\tabnum}[1]{\hyperref[#1]{\textcolor{appendixred}{\ref*{#1}}}}
\newcommand{\eqnum}[1]{\hyperref[#1]{\textcolor{appendixred}{\ref*{#1}}}}
\newcolumntype{Y}{>{\raggedright\arraybackslash}X}

\begin{document}
\raggedbottom
\vspace*{-39pt}
\maketitle
\pagestyle{plain}
\vspace{-17pt}

\begin{abstract}
World-action models (WAMs) learn future scene dynamics alongside actions for autonomous driving, yet how world representations affect planning remains unclear. We propose ReWAM, a unified framework for studying how world representations shape planning. Under a common architecture, ReWAM instantiates inverse dynamics model, world model, and world-action model across nine representations spanning VAE latents, visual foundation features, and driving-specific BEV features, while making even implicit foundation latents visually inspectable as videos. We evaluate these models progressively through action recovery, appearance-agnostic world-action consistency, and planning, revealing aligned representation trends and an advantage for visual foundation representations. Within the same framework, we further compare world-action interaction paradigms and introduce a new method that directs world-prediction supervision to action generation during training while retaining action-only inference. ReWAM achieves strong planning performance, reaching 91.6 PDMS on \texttt{navtest} and 39.3 EPDMS on \texttt{navhard}. Its efficient variant retains 91.6 PDMS on \texttt{navtest} at 59 ms, $3.6\times$ faster than inference with future-world generation.
\end{abstract}

\vspace{-5pt}
\begin{figure}[H]
\centering
\includegraphics[width=\linewidth]{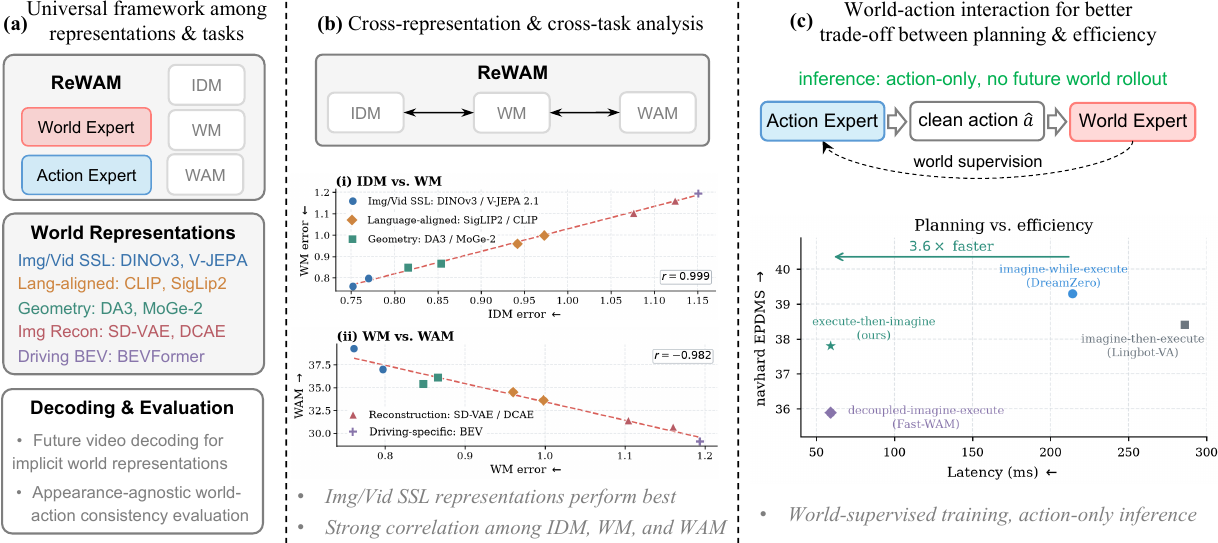}
\vspace{-15pt}
\caption{\textbf{Overview of ReWAM.} ReWAM provides a unified framework for analyzing how world representations and world-action interaction shape planning. (a) A shared architecture instantiates inverse dynamics model (IDM), world model (WM), and world-action model (WAM) across diverse representations, with video decoding for even implicit latents and appearance-agnostic WM evaluation. (b) Cross-representation analysis reveals aligned trends in action recovery (IDM), world-action consistency (WM), and planning (WAM). (c) Controlled interaction comparisons motivate a new method to direct world supervision to action generation and retain fast action-only inference.}
\label{fig:teaser}
\end{figure}
\vspace{-13pt}

\section{Introduction}
\label{sec:introduction}
World-action models (WAMs) learn future scene evolution together with actions to strengthen autonomous driving~\citep{epona,pwm,drivelaw,driveva,drivevlaw0,driveworldvla}. Their success raises a central question: \emph{which world representations best support planning, and how should world modeling guide effective and efficient action generation?}

First, representation choice remains tied to individual WAM designs. Video-generative approaches typically inherit VAE latents optimized for reconstruction rather than semantic structure~\citep{epona,drivelaw,driveva}, while implicit feature-predictive approaches use learned visual or BEV states whose prediction is difficult to inspect directly~\citep{law,wote,latentwam}. Recent methods enrich world prediction with semantics and geometry~\citep{eponav2,fourdwam}, but comparisons across architectures leave the effect of representation choice unclear. A common framework is needed to identify representations that best support planning.

Second, world modeling evaluation remains disconnected from planning. Existing studies emphasize downstream planning scores or decoded-video quality~\citep{epona,drivelaw,driveva}. Metrics such as FID and FVD~\citep{fid,fvd} do not directly measure whether a predicted future follows its action condition, and comparisons across representations also depend on decoder quality. This leaves a fundamental relationship poorly understood: whether action-consistent world prediction translates into stronger planning.

Third, world-action interaction creates a tension between planning performance and inference cost. Generating future worlds before or alongside actions requires expensive iterative prediction~\citep{drivelaw,dreamzero,driveva}. Decoupled approaches such as Fast-WAM~\citep{fastwam} and UNIVERSE~\citep{universe} retain world supervision during training while enabling action-only inference. However, our controlled comparison shows that fully-decoupled world and action supervision sacrifices planning performance, especially in challenging scenarios. Preserving the benefits of world modeling at low inference cost remains critical for deployment.

Therefore, we present \emph{\textbf{Re}presentation-Centric \textbf{W}orld-\textbf{A}ction \textbf{M}odeling} (\textbf{ReWAM}) in this paper, a unified framework for studying world representations and action planning. Our contributions are summarized in Figure~\fignum{fig:teaser}. \textbf{(1)} Our central contribution is a common architecture that instantiates inverse dynamics model (IDM), world model (WM), and world-action model (WAM) across low-dimensional reconstruction latents, high-dimensional visual foundation features, and driving-specific BEV features, enabling controlled representation-centric analysis across tasks. It also enables visual inspection for even implicit world representations (Figure~\fignum[a]{fig:teaser}). \textbf{(2)} We evaluate three capabilities across nine representations: IDM action recovery, WM world-action consistency under an appearance-agnostic protocol, and WAM planning (Figure~\fignum[b]{fig:teaser}). The results reveal strongly aligned representation trends: image/video self-supervised representations lead, while foundation representations outperform reconstruction and BEV alternatives, providing empirical guidance for world-representation design. \textbf{(3)} A systematic analysis of world-action interaction motivates \emph{execute-then-imagine} (ETI), which directs world-dynamics supervision to action generation during training while retaining action-only inference (Figure~\fignum[c]{fig:teaser}). With effective representation selection, ETI reaches 91.6 PDMS on NAVSIM v1, 91.7 EPDMS on NAVSIM v2, and 37.8 EPDMS on \texttt{navhard}~\citep{navsim,navsimv2}, while running $3.6\times$ faster than inference with future-world generation.
Furthermore, ReWAM is the first world modeling method that sustains minute-long driving rollouts in implicit latent space (e.g., DINOv3) to our knowledge.

\section{ReWAM: Representation-Centric World-Action Modeling}
\label{sec:framework}
ReWAM treats visual-encoder latents as world representations in a common architecture for inverse dynamics modeling (IDM), action-conditioned world modeling (WM), and joint world-action modeling (WAM). For representation $r$, its encoder maps video frames to world tokens $f_t$, while a shallow MLP maps ego waypoints to action tokens $a_t$, where $t\leq 0$ denotes history and $t>0$ the future. Figure~\fignum[a--c]{fig:framework} instantiates the three tasks through their clean conditions, prediction targets, and attention masks. We compare nine representations: image/video self-supervision (DINOv3 and V-JEPA 2.1~\citep{dinov3,vjepa21}), language alignment (CLIP and SigLIP~2~\citep{clip,siglip2}), geometry (DA3 and MoGe-2~\citep{da3,moge2}), reconstruction (SD-VAE and DCAE~\citep{ldm,dcae}), and driving-specific BEV from BEVFormer~\citep{bevformer}. For a world representation $r$ and $\mathrm{task}\in\{\mathrm{IDM},\mathrm{WM},\mathrm{WAM}\}$ (Secs.~\ref{sec:idm}--\ref{sec:wam}), we denote the corresponding model by $\mathcal{M}_{r}^{\mathrm{task}}$.
All variants of $\mathcal{M}_{r}^{\mathrm{task}}$ share a Mixture-of-Transformers (MoT) diffusion architecture~\citep{mot} but are trained independently. Modality-specific world and action experts exchange \mbox{information} through masked joint attention. Condition tokens remain clean, while target tokens are generated through flow matching~\citep{flowmatching} at denoising times $\tau_w$ and $\tau_a$.

To accommodate high-dimensional world latents and low-dimensional actions, we equip MoT with the DDT-inspired wide head from RAE~\citep{ddt,rae} (\appref{app:mot_ddt}). For implicit latents such as DINOv3 and V-JEPA 2.1, an optional RAE-style ViT decoder maps predicted world tokens to video frames (Figure~\fignum[d]{fig:framework}), \emph{making implicit world predictions visually inspectable.}

\begin{figure}[t!]
\vspace*{-15pt}
\centering
\includegraphics[width=0.85\linewidth]{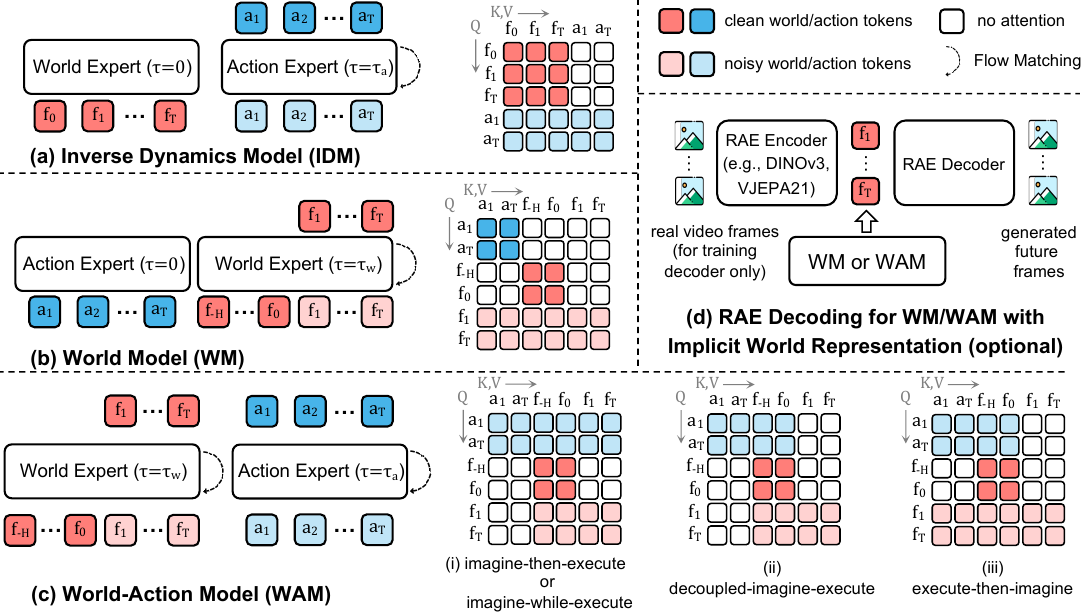}
\setlength{\abovecaptionskip}{-2pt}
\caption{\textbf{The ReWAM framework.} Different clean conditions, prediction targets, and attention masks instantiate (a) IDM, (b) action-conditioned WM, and (c) WAM within a common architecture. Historical actions, ego states, and driving commands supplied to the WM and WAM are omitted for clarity. (d) RAE decoder maps implicit world representations to video frames for visual inspection.}
\label{fig:framework}
\end{figure}

\subsection{Inverse Dynamics Model}
\label{sec:idm}
As shown in Figure~\fignum[a]{fig:framework}, the IDM maps the world tokens of an observed video sequence to the action trajectory underlying that sequence:
\begin{small}
\begin{equation}
\hat a_{1:T} = \mathcal{M}_{r}^{\mathrm{IDM}}(f_{0:T};\epsilon_a),
\label{eq:idm}
\end{equation}
\end{small}where $f_{0:T}=(f_0,\ldots,f_T)$ are world tokens encoded in representation $r$, $\hat a_{1:T}=(\hat a_1,\ldots,\hat a_T)$ is the recovered future action trajectory, and $\epsilon_a$ initializes action generation with Gaussian noise. Under the mask in Figure~\fignum[a]{fig:framework}, the world stream remains clean ($\tau_w=0$) and cannot attend to the target actions, whereas the action expert denoises future action tokens at $\tau_a$ while attending to the complete world-token sequence. \emph{Recovering actions from video therefore measures how faithfully representation $r$ maps world dynamics into action space, which is essential for planning.}

We train each IDM on the NAVSIM~\citep{navsim} \texttt{navtrain} split and evaluate action recovery from video on \texttt{navtest}. Table~\tabnum{tab:idm} reports average displacement error (ADE), final displacement error (FDE), and their mean (Overall), all measured in meters. Figure~\fignum[a]{fig:idm-overall} visualizes Overall error by representation family, where lower values indicate more accurate action recovery.
We can see that reconstruction-oriented SD-VAE and DCAE trail the 2D foundation representations, highlighting the importance of high-level visual knowledge beyond image reconstruction and compression for action alignment. Among foundation representations, self-supervised DINOv3 and V-JEPA 2.1 outperform language-aligned CLIP and SigLIP~2 and geometry-oriented DA3 and MoGe-2. The driving-specific BEV also trails the general-purpose foundation representations. \emph{Overall, image/video self-supervision offers the best action alignment and the strongest recovery capability.}

\subsection{World Model}
\label{sec:wm}
As shown in Figure~\fignum[b]{fig:framework}, the action-conditioned WM maps historical world tokens and a future action trajectory to future world tokens:
\begin{small}
\begin{equation}
\hat f_{1:T}=\mathcal{M}_{r}^{\mathrm{WM}}(f_{-H:0},a_{1:T};\epsilon_w),
\label{eq:wm}
\end{equation}
\end{small}where $f_{-H:0}$ provides the observed history, $a_{1:T}$ specifies the future trajectory, and $\epsilon_w$ initializes world generation with Gaussian noise. Under the mask in Figure~\fignum[b]{fig:framework}, future world tokens attend to the historical world stream, clean actions, and themselves, whereas action tokens and historical world tokens cannot attend to future world tokens, avoiding leakage. Thus, action tokens remain clean ($\tau_a=0$), while the world expert denoises $\hat f_{1:T}$ across $\tau_w$. \emph{Predicting future world latents given future actions tests the model's ability to reason about action-induced world dynamics.}

\begin{table}[t!]
\vspace{-10pt}
\centering
\vspace{4pt}
\resizebox{0.83\linewidth}{!}{\begingroup
\setlength{\tabcolsep}{3pt}
\scriptsize
\begin{tabular}{lrrrrrrrrr}
\toprule
Metric & DINOv3 & V-JEPA 2.1 & SigLIP2 & CLIP & DA3 & MoGe-2 & SD-VAE & DCAE & BEV \\
\midrule
ADE (m) $\downarrow$ & \textbf{0.567} & 0.599 & 0.703 & 0.750 & 0.723 & 0.609 & 0.942 & 0.977 & 0.919 \\
FDE (m) $\downarrow$ & \textbf{0.938} & 0.942 & 1.182 & 1.196 & 0.984 & 1.024 & 1.211 & 1.270 & 1.383 \\
Overall (m) $\downarrow$ & \textbf{0.752} & 0.770 & 0.942 & 0.973 & 0.854 & 0.816 & 1.076 & 1.124 & 1.151 \\
\bottomrule
\end{tabular}
\endgroup
}
\caption{\textbf{IDM action recovery on NAVSIM \texttt{navtest}.}}
\label{tab:idm}
\end{table}

\begin{figure}[t!]
\centering
\includegraphics[width=0.95\linewidth]{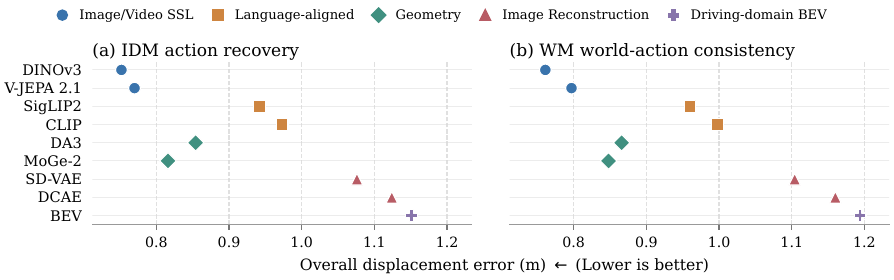}
\vspace{-5pt}
\caption{\textbf{IDM and WM across representations.} (a) IDM action recovery. (b) appearance-agnostic WM evaluation via world-action consistency. Colors and markers show representation families.}
\label{fig:idm-overall}
\label{fig:wm-overall}
\end{figure}

\begin{figure}[htbp]
\centering
\includegraphics[width=0.99\linewidth]{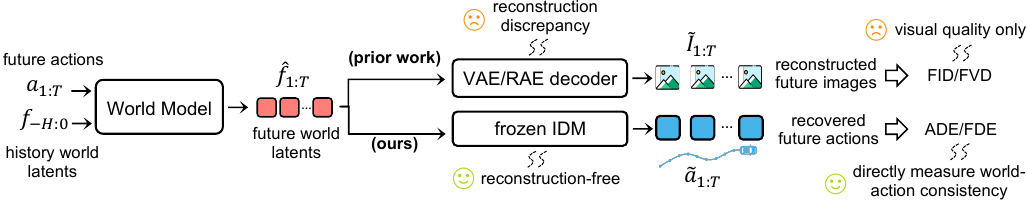}
\vspace{-5pt}
\caption{\textbf{Appearance-agnostic WM evaluation via world-action consistency.}}
\label{fig:evaluation}
\end{figure}

\paragraph{Appearance-agnostic WM evaluation via world-action consistency.}
Existing WAMs are evaluated mainly through downstream planning~\citep{driveva,eponav2} or FID and FVD on decoded videos~\citep{fid,fvd,epona,drivelaw}. FID and FVD measure visual fidelity and temporal coherence, but do not test whether a predicted future follows the world dynamics induced by actions. They are also confounded by differences in decoder quality across world representations. We therefore evaluate the WM through world-action consistency in predicted latent space. For each representation $r$, the WM generates $\hat f_{1:T}$ conditioned on $a_{1:T}$, and the frozen IDM of the same representation recovers the implied actions:
\begin{small}
\begin{equation}
\tilde a_{1:T}=\mathcal{M}_{r}^{\mathrm{IDM}}(f_0,\hat f_{1:T};\epsilon_a).
\label{eq:wm-alignment}
\end{equation}
\end{small}Passing $\hat f_{1:T}$ directly to the IDM bypasses video rendering, yielding an appearance-agnostic measure of world-action consistency that jointly reflects WM prediction and IDM action recovery (Figure~\fignum{fig:evaluation}).

We pretrain each WM on the nuPlan~\citep{nuplan} and fine-tune it on NAVSIM. We then report world-action consistency as ADE, FDE, and their mean (Overall) between $\tilde a_{1:T}$ and $a_{1:T}$ on \texttt{navtest} split in Table~\tabnum{tab:wm-alignment}, with Overall visualized in Figure~\fignum[b]{fig:wm-overall}. The results mirror the IDM ordering: self-supervised representations lead language-aligned and geometry-oriented alternatives, while all foundation representations outperform reconstruction representations and driving-specific BEV. \emph{Overall, stronger action recovery across representations is associated with greater world-action consistency in world model predictions.}

\subsection{World-Action Model}
\label{sec:wam}
As shown in Figure~\fignum[c]{fig:framework}, the WAM maps historical world tokens to jointly generate future world and action tokens:
\begin{small}
\begin{equation}
(\hat f_{1:T},\hat a_{1:T})
=\mathcal{M}_{r}^{\mathrm{WAM}}(f_{-H:0};\epsilon_w,\epsilon_a),
\label{eq:wam}
\end{equation}
\end{small}where $f_{-H:0}$ provides the observed world history, and $\epsilon_w$ and $\epsilon_a$ denote the initial Gaussian noise for future-world and action generation, respectively. This design follows the premise underlying WAMs that \emph{learning to predict future world evolution improves reasoning about world dynamics and, in turn, provides stronger support for action planning.}

\begin{table}[htbp]
\centering
\resizebox{0.83\linewidth}{!}{\begingroup
\setlength{\tabcolsep}{3pt}
\scriptsize
\begin{tabular}{lrrrrrrrrr}
\toprule
Metric & DINOv3 & V-JEPA 2.1 & SigLIP2 & CLIP & DA3 & MoGe-2 & SD-VAE & DCAE & BEV \\
\midrule
ADE (m) $\downarrow$ & \textbf{0.575} & 0.669 & 0.719 & 0.769 & 0.734 & 0.639 & 0.963 & 1.001 & 0.942 \\
FDE (m) $\downarrow$ & 0.947 & \textbf{0.925} & 1.201 & 1.227 & 0.998 & 1.057 & 1.245 & 1.319 & 1.446 \\
Overall (m) $\downarrow$ & \textbf{0.761} & 0.797 & 0.960 & 0.998 & 0.866 & 0.848 & 1.104 & 1.160 & 1.194 \\
\bottomrule
\end{tabular}
\endgroup
}
\caption{\textbf{Appearance-agnostic WM evaluation on NAVSIM \texttt{navtest} via world-action consistency.} Errors are measured between the conditioning and IDM-recovered future action trajectories.}
\label{tab:wm-alignment}
\vspace{-5pt}
\end{table}

Accordingly, WAMs commonly generate future world latents at inference to guide action generation. In Figure~\fignum[c-i]{fig:framework}, an asymmetric attention mask allows future action tokens to attend to future world tokens while blocking the reverse direction. Although recent methods omit explicit future-world prediction for efficiency~\citep{fastwam,universe}, we use \emph{imagine-while-execute} (IWE), a common design in existing WAMs~\citep{dreamzero,driveva}, as the reference interaction in this section. IWE jointly denoises future world and action tokens during training and inference. At each sampling step, the two experts predict velocity fields at $\tau_w$ and $\tau_a$, respectively, and advance both token states toward their clean endpoints. This provides a consistent basis for comparing world representations. Alternative interaction paradigms are studied in Sec.~\ref{sec:interaction}.

We train the WAM variants on NAVSIM \texttt{navtrain}, typically initializing each from the pretrained WM of the same representation. We evaluate them on \texttt{navtest} under both v1 and v2 protocols, and on \texttt{navhard}~\citep{navsimv2} under v2. Compared with \texttt{navtest}, \texttt{navhard} adds challenging driving cases and a second stage with perturbed observations. It therefore requires stronger world dynamics reasoning. Table~\tabnum{tab:wam-representations} reports the results.
Across these evaluations, foundation representations outperform reconstruction-oriented SD-VAE and DCAE as well as driving-specific BEV. Image/video self-supervised representations further lead language-aligned and geometry-oriented representations, especially on \texttt{navhard}. \emph{This ordering closely matches the trends in IDM action recovery and WM world-action consistency.} \textbf{Unless otherwise specified, we use DINOv3 as the default world representation for ReWAM throughout the remainder of this paper.}

\begin{table}[htbp]
\centering
\vspace{2pt}
\resizebox{0.85\linewidth}{!}{\begingroup
\setlength{\tabcolsep}{3pt}
\scriptsize
\begin{tabular}{lrrrrrrrrr}
\toprule
Metric & DINOv3 & V-JEPA 2.1 & SigLIP2 & CLIP & DA3 & MoGe-2 & SD-VAE & DCAE & BEV \\
\midrule
PDMS (v1) $\uparrow$ & \textbf{91.6} & 91.2 & 90.2 & 89.9 & 90.3 & 90.3 & 88.9 & 88.4 & 89.0 \\
EPDMS (v2) $\uparrow$ & \textbf{91.7} & 91.5 & 90.5 & 90.2 & 90.9 & 90.8 & 89.4 & 88.9 & 88.8 \\
EPDMS (navhard) $\uparrow$ & \textbf{39.3} & 37.0 & 34.5 & 33.6 & 36.1 & 35.4 & 31.4 & 30.7 & 29.1 \\
\bottomrule
\end{tabular}
\endgroup
}
\caption{\textbf{Planning across world representations.} We compare \emph{imagine-while-execute} WAMs on NAVSIM v1 and v2 \texttt{navtest}. \texttt{navhard} uses the v2 protocol.}
\label{tab:wam-representations}
\vspace{-3pt}
\end{table}

\begin{figure}[b!]
\centering
\includegraphics[width=0.9\linewidth]{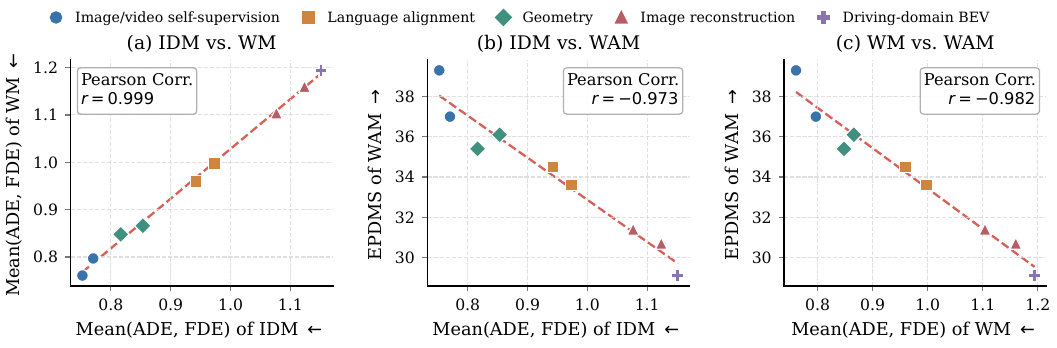}
\vspace{-5pt}
\caption{\textbf{Cross-representation relationships among IDM, WM, and WAM.} Colors and markers denote representation families, dashed lines show least-squares fits, and inset values report Pearson correlation $r$. Lower is better for IDM/WM errors, while higher is better for WAM EPDMS.}
\label{fig:representation-trends}
\end{figure}

To quantify this relationship, Figure~\fignum{fig:representation-trends} reports pairwise Pearson correlations among IDM, WM, and WAM \texttt{navhard} metrics across nine representations. All three pairs show strong associations: IDM and WM errors rise together, while both decline as WAM EPDMS improves. \emph{These trends reveal a tight empirical link among IDM action-space alignment, WM world-action consistency, and WAM planning across representations.}

\subsection{Design Choices of World-Action Interaction}
\label{sec:interaction}
As discussed by \citet{fastwam}, existing WAMs commonly use \emph{imagine-while-execute} (IWE) or \emph{imagine-then-execute} (ITE) interaction methods, as illustrated in Figure~\fignum[c-i]{fig:framework}. Both adopt an asymmetric attention mask: future action tokens attend to future world tokens but not vice versa, allowing predicted dynamics to guide action generation. IWE jointly denoises both streams, so action tokens attend to evolving noisy world states. ITE denoises the world first, then actions against a clean-world key-value (KV) cache. Both require future-world generation at inference, making IWE slow and ITE even slower due to its two-stage world-then-action denoising process.

Several WAM designs retain future-world supervision during training while enabling action-only inference~\citep{fastwam,epona,universe}. In ReWAM, this design corresponds to \emph{decoupled-imagine-execute} (DIE), which mutually masks future world and action tokens such that they interact only through the fixed clean context (Figure~\fignum[c-ii]{fig:framework}). We compare DIE with IWE, ITE, and an \emph{execute-only} (EO) baseline under a shared setup. Table~\tabnum{tab:interaction} shows that DIE matches the low latency of EO but trails IWE and ITE in planning, especially on \texttt{navhard}. We attribute this gap to the bidirectional mask, which removes a direct gradient path between the two streams and limits the effect of world modeling on action planning.

To mitigate this issue, we introduce \emph{execute-then-imagine} (ETI) as shown in Figure~\fignum[c-iii]{fig:framework}. ETI reverses the asymmetric dependency of IWE and ITE: actions are generated without future-world rollout, while future world tokens attend to future actions. \emph{This enables world dynamics supervision to directly shape the action expert while preserving action-only inference.} We use two training variants (\appref{app:eti}). ETI-sync synchronously denoises both streams, so world tokens attend to noisy action tokens. ETI-cache first rolls out clean actions differentiably, then passes their tokens through the action expert at $\tau_a=0$ to cache layerwise K/V for world denoising. At inference, both variants plan using only the action rollout.
Table~\tabnum{tab:interaction} reports the results. By removing future-world generation at inference, ETI-sync and ETI-cache run at $\sim$60 ms, matching the latency of DIE and EO while making ETI approximately $3.6\times$ faster than IWE and $4.8\times$ faster than ITE. ETI-cache matches the best result on \texttt{navtest} and approaches IWE and ITE on \texttt{navhard}, providing a better balance between planning performance and inference latency than DIE. ETI-sync offers only a modest gain over DIE, likely because sparse, noisy actions provide weak conditions for world denoising during synchronous training. ETI-cache instead uses clean self-rolled-out actions, providing a stable information path from world supervision to planning.

\begin{table}[H]
\centering
\vspace{0pt}
\resizebox{0.855\linewidth}{!}{\begingroup
\setlength{\tabcolsep}{5pt}
\scriptsize
\begin{tabular}{lcccccc}
\toprule
Metric & IWE & ITE & EO & DIE & ETI-sync & ETI-cache \\
\midrule
Future world generation at inference & Yes & Yes & No & No & No & No \\
Latency (ms) $\downarrow$ & 214ms & 286ms & \textbf{59ms} & \textbf{59ms} & 60ms & \textbf{59ms} \\
PDMS (v1) $\uparrow$ & \textbf{91.6} & 91.5 & 88.4 & 90.9 & 91.2 & \textbf{91.6} \\
EPDMS (v2) $\uparrow$ & \textbf{91.7} & 91.5 & 88.7 & 91.2 & 91.3 & \textbf{91.7} \\
EPDMS (navhard) $\uparrow$ & \textbf{39.3} & 38.4 & 30.6 & 35.9 & 36.2 & 37.8 \\
\bottomrule
\end{tabular}
\endgroup
}
\caption{\textbf{World-action interaction comparison.} We report planning performance and inference latency. NAVSIM v1 and v2 use \texttt{navtest}. \texttt{navhard} uses the v2 protocol.}
\label{tab:interaction}
\end{table}

\section{Comparison with State-of-the-Art Methods}
\label{sec:sota}
\subsection{Planning Performance}
Tables~\tabnum{tab:sota-v1} and~\tabnum{tab:sota-navhard} compare ReWAM with representative methods on NAVSIM v1 \texttt{navtest} and NAVSIM v2 \texttt{navhard}, respectively. Table~\tabnum{tab:sota-v1} covers traditional end-to-end and world-action methods, while Table~\tabnum{tab:sota-navhard} reports WAM model size, latency (see \appref{app:evaluation-details}), and two-stage EPDMS. ReWAM achieves the best overall planning performance on both benchmarks, outperforming recent WAMs including DriveVA~\citep{driveva}, DriveWorld-VLA~\citep{driveworldvla}, UNIVERSE~\citep{universe}, DriveVLA-W0~\citep{drivevlaw0}, DriveLaW~\citep{drivelaw}, and EponaV2~\citep{eponav2}. It also surpasses methods using multi-camera and LiDAR inputs~\citep{diffusiondrive,wote} or simulator-based reinforcement fine-tuning~\citep{recogdrive,sgdrive}. On \texttt{navhard}, this advantage persists under both real observations and perturbed synthetic follow-up observations. ETI-cache preserves strong planning with action-only inference and the lowest measured latency, providing the best balance between planning performance and efficiency.

\begin{table}[H]
\centering
\scriptsize
\setlength{\tabcolsep}{2.2pt}
\resizebox{0.72\linewidth}{!}{%
\begin{tabular}{lccccccc}
\toprule
Method & Sensors & NC & DAC & TTC & C & EP & PDMS \\
\midrule
\multicolumn{8}{l}{\textit{Traditional end-to-end methods}} \\
TransFuser~\citep{transfuser} & 3C+L & 97.7 & 92.8 & 92.8 & \textbf{100.0} & 79.2 & 84.0 \\
DiffusionDrive~\citep{diffusiondrive} & 3C+L & 98.2 & 96.2 & 94.7 & \textbf{100.0} & 82.2 & 88.1 \\
ReCogDrive (RFT)~\citep{recogdrive} & 3C & 97.9 & 97.3 & 94.9 & \textbf{100.0} & \textbf{87.3} & 90.8 \\
SGDrive (RFT)~\citep{sgdrive} & Front C & 98.6 & 97.8 & 96.2 & \textbf{100.0} & 85.8 & 91.1 \\
\midrule
\multicolumn{8}{l}{\textit{World-action model methods}} \\
LAW~\citep{law} & Front C & 96.4 & 95.4 & 88.7 & \underline{99.9} & 81.7 & 84.6 \\
Epona~\citep{epona} & Front C & 97.9 & 95.1 & 93.8 & \underline{99.9} & 80.4 & 86.2 \\
WoTE~\citep{wote} & 3C+L & 98.5 & 96.8 & 94.9 & \underline{99.9} & 81.9 & 88.3 \\
DriveVLA-W0~\citep{drivevlaw0} & Front C & 98.4 & 95.3 & 95.2 & \textbf{100.0} & 80.9 & 87.2 \\
PWM~\citep{pwm} & Front C & 98.6 & 95.9 & 95.4 & \textbf{100.0} & 81.8 & 88.1 \\
DriveLaW~\citep{drivelaw} & Front C & 99.0 & 97.1 & 96.7 & \textbf{100.0} & 81.3 & 89.1 \\
CoWorld-VLA~\citep{coworldvla} & Front C & \underline{99.1} & 97.0 & 96.5 & \textbf{100.0} & 84.0 & 90.0 \\
DriveVA~\citep{driveva} & Front C & \textbf{99.2} & 97.5 & \textbf{98.7} & \textbf{100.0} & 83.5 & 90.9 \\
DriveWorld-VLA~\citep{driveworldvla} & 3C & \underline{99.1} & \underline{98.2} & 96.1 & \textbf{100.0} & \underline{85.9} & \underline{91.3} \\
UNIVERSE~\citep{universe} & Front C & \underline{99.1} & 97.6 & \underline{98.5} & \textbf{100.0} & 83.6 & 91.0 \\
\midrule
ReWAM (IWE) & Front C & \textbf{99.2} & \textbf{98.6} & 97.4 & \textbf{100.0} & 84.7 & \textbf{91.6} \\
ReWAM (ETI-cache) & Front C & \textbf{99.2} & \textbf{98.6} & 96.8 & \textbf{100.0} & 85.2 & \textbf{91.6} \\
\bottomrule
\end{tabular}}
\caption{\textbf{Comparison on the NAVSIM v1 \texttt{navtest} split.} C and L denote camera and LiDAR inputs. RFT denotes reinforcement fine-tuning.}
\label{tab:sota-v1}
\end{table}

\begin{table}[H]
\centering
\vspace{-5pt}
\scriptsize
\setlength{\tabcolsep}{2.2pt}
\resizebox{0.92\linewidth}{!}{%
\begin{tabular}{lcc lcccccccccc}
\toprule
Method & Params & Latency & Stage & NC & DAC & DDC & TLC & EP & TTC & LK & HC & EC & EPDMS \\
\midrule
DriveVLA-W0 & \multirow{2}{*}{9.3B} & \multirow{2}{*}{1418ms} & S1 & 96.8 & 83.3 & 99.0 & 99.6 & \textbf{84.6} & 95.3 & 96.4 & \underline{97.6} & 78.2 & \multirow{2}{*}{24.4} \\
\citep{drivevlaw0} & & & S2 & 76.8 & 64.3 & 79.9 & 98.3 & \textbf{89.2} & 75.0 & 46.8 & 95.8 & 53.1 & \\
\addlinespace[1pt]
Epona & \multirow{2}{*}{\underline{2.5B}} & \multirow{2}{*}{1055ms} & S1 & 94.7 & 79.3 & 96.9 & 99.3 & 83.5 & 93.8 & 93.3 & \underline{97.6} & 57.3 & \multirow{2}{*}{25.0} \\
\citep{epona} & & & S2 & 80.5 & 69.2 & 82.8 & \underline{98.8} & 85.5 & 77.4 & 46.5 & \textbf{96.7} & 47.4 & \\
\addlinespace[1pt]
DriveLaW & \multirow{2}{*}{8.1B} & \multirow{2}{*}{1547ms} & S1 & {97.3} & 89.1 & 99.2 & 99.6 & \underline{84.3} & \underline{97.1} & 96.2 & \textbf{97.8} & 67.6 & \multirow{2}{*}{30.6} \\
\citep{drivelaw} & & & S2 & 82.5 & 67.6 & 83.5 & 98.1 & 84.8 & 78.5 & 45.8 & \underline{96.4} & 57.3 & \\
\addlinespace[1pt]
DriveVA & \multirow{2}{*}{11.4B} & \multirow{2}{*}{476ms} & S1 & \underline{97.6} & 92.4 & 99.4 & 99.6 & 82.7 & 96.9 & 97.8 & \underline{97.6} & 36.0 & \multirow{2}{*}{30.5} \\
\citep{driveva} & & & S2 & 81.6 & 74.7 & 85.5 & 98.1 & \underline{87.8} & 78.4 & 49.4 & 94.8 & 16.3 & \\
\addlinespace[1pt]
EponaV2 & \multirow{2}{*}{6.7B} & \multirow{2}{*}{--} & S1 & {97.3} & 90.7 & 99.4 & \textbf{100.0} & 83.3 & \textbf{97.3} & 97.3 & \underline{97.6} & 60.9 & \multirow{2}{*}{36.1} \\
\citep{eponav2} & & & S2 & \underline{83.6} & \underline{78.0} & \textbf{88.0} & \textbf{98.9} & 86.0 & \underline{80.3} & 50.1 & 96.1 & 52.0 & \\
\midrule
\multirow{2}{*}{ReWAM (IWE)} & \multirow{2}{*}{\textbf{698M}} & \multirow{2}{*}{\underline{214ms}} & S1 & \textbf{98.3} & \underline{94.7} & \underline{99.6} & \underline{99.8} & 83.4 & \underline{97.1} & \underline{98.2} & \textbf{97.8} & \textbf{80.0} & \multirow{2}{*}{\textbf{39.3}} \\
& & & S2 & \textbf{84.2} & \textbf{78.1} & 86.5 & {98.6} & 84.6 & \textbf{81.0} & \textbf{52.5} & 96.1 & \textbf{70.8} & \\
\addlinespace[1pt]
\multirow{2}{*}{ReWAM (ETI-cache)} & \multirow{2}{*}{\textbf{698M}} & \multirow{2}{*}{\textbf{59ms}} & S1 & 97.2 & \textbf{94.9} & \textbf{99.9} & 99.6 & 84.0 & \textbf{97.3} & \textbf{98.7} & \textbf{97.8} & \underline{78.7} & \multirow{2}{*}{\underline{37.8}} \\
& & & S2 & 81.9 & 77.8 & \underline{87.0} & 98.0 & {86.4} & 78.3 & \underline{51.5} & {96.3} & \underline{66.8} & \\
\bottomrule
\end{tabular}}
\caption{\textbf{Comparison on NAVSIM v2 \texttt{navhard}.} S1 and S2 denote real-observation and synthetic follow-up stages, respectively. EPDMS is the final two-stage score. Latency is unavailable for EponaV2 due to the absence of open-source code implementation.}
\label{tab:sota-navhard}
\end{table}

Our method is further evaluated on NAVSIM v2 and achieves 91.7 EPDMS (\appref{app:results_v2}).

\subsection{Qualitative World-Action Consistency}
\begin{figure}[t!]
\centering
\includegraphics[width=\linewidth]{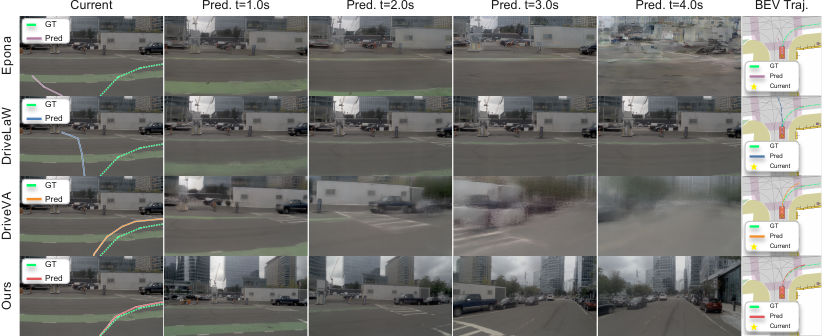}
\caption{\textbf{World-action consistency across WAMs.} Predicted (solid) and ground-truth (dashed) trajectories are projected onto the current frame and shown in BEV alongside generated future frames.}
\label{fig:sota-world-action}
\end{figure}

Figure~\fignum{fig:sota-world-action} compares Epona~\citep{epona}, DriveLaW~\citep{drivelaw}, DriveVA~\citep{driveva}, and ReWAM on the same driving scene. Projecting each model's predicted action trajectory onto the current frame allows direct comparison between its planned path and the ego motion implied by its generated future frames. ReWAM follows the ground-truth path closely, and its visual rollout precisely depicts motion along that path. The other WAMs show larger trajectory deviations or weaker correspondence between their planned paths and generated futures. This combination of accurate planning and consistent world prediction illustrates how ReWAM integrates the two tasks. \emph{Additional visualizations can be found in our \appref{app:additional-visualizations} and supplementary videos.}

\section{Discussions}
\label{sec:discussions}
\paragraph{How well does ReWAM transfer to unseen domains?}
Table~\tabnum{tab:zero-shot} evaluates zero-shot transfer from NAVSIM to nuScenes~\citep{nuscenes} and Bench2Drive (CARLA)~\citep{bench2drive}, without target-domain fine-tuning (see \appref{app:evaluation-details}). ReWAM outperforms prior WAM methods in both average L2 error and collision rate on each domain, with particularly large margins on nuScenes. Notably, our ReWAM model is trained from scratch only on driving data, while DriveVA~\citep{driveva} builds on the web-scale pretrained Wan 2.2~\citep{wan2025}. Together with our representation comparisons, these results suggest that informative world representations support planning that generalizes across driving domains. \emph{Qualitative results can be found in our \appref{app:additional-visualizations}.}

\begin{table}[htbp]
\centering
\setlength{\tabcolsep}{3pt}
\resizebox{\linewidth}{!}{%
\begin{tabular}{l*{4}{ccc>{\columncolor{black!12}}c}}
\toprule
& \multicolumn{8}{c}{nuScenes} & \multicolumn{8}{c}{Bench2Drive (CARLA)} \\
\cmidrule(lr){2-9}\cmidrule(lr){10-17}
& \multicolumn{4}{c}{L2 (m) $\downarrow$} & \multicolumn{4}{c}{Collision (\%) $\downarrow$} & \multicolumn{4}{c}{L2 (m) $\downarrow$} & \multicolumn{4}{c}{Collision (\%) $\downarrow$} \\
\cmidrule(lr){2-5}\cmidrule(lr){6-9}\cmidrule(lr){10-13}\cmidrule(lr){14-17}
Method & 1s & 2s & 3s & Avg. & 1s & 2s & 3s & Avg. & 1s & 2s & 3s & Avg. & 1s & 2s & 3s & Avg. \\
\midrule
DriveVLA-W0 & 0.43 & 1.26 & 2.60 & 1.43 & 0.22 & 0.66 & 1.42 & 0.77 & 1.01 & 2.77 & 5.22 & 3.00 & 1.49 & 2.53 & 3.53 & 2.52 \\
PWM & 2.06 & 3.91 & 6.00 & 3.99 & 0.12 & 0.15 & 0.86 & 0.36 & 1.70 & 2.74 & 3.97 & 2.80 & 4.01 & 3.73 & 3.53 & 3.76 \\
DriveVA & 0.33 & 0.76 & 1.43 & 0.84 & 0.00 & 0.07 & 0.12 & 0.06 & 0.69 & 1.29 & \textbf{2.03} & 1.33 & 1.38 & 1.97 & 2.65 & 2.00 \\
\midrule
ReWAM & \textbf{0.12} & \textbf{0.32} & \textbf{0.64} & \textbf{0.36} & \textbf{0.00} & \textbf{0.00} & \textbf{0.04} & \textbf{0.01} & \textbf{0.55} & \textbf{1.23} & 2.12 & \textbf{1.30} & \textbf{0.95} & \textbf{1.56} & \textbf{2.42} & \textbf{1.64} \\
\bottomrule
\end{tabular}
}
\caption{\textbf{Zero-shot planning on nuScenes and Bench2Drive (CARLA).} All methods are world action models trained only on NAVSIM without target-domain fine-tuning while DriveVA~\citep{driveva} is initialized from web-scale pretrained Wan 2.2. Baseline values are adopted from DriveVA.}
\label{tab:zero-shot}
\end{table}

\begin{figure}[htbp]
\centering
\vspace{-3pt}
\includegraphics[width=0.97\linewidth,pagebox=cropbox]{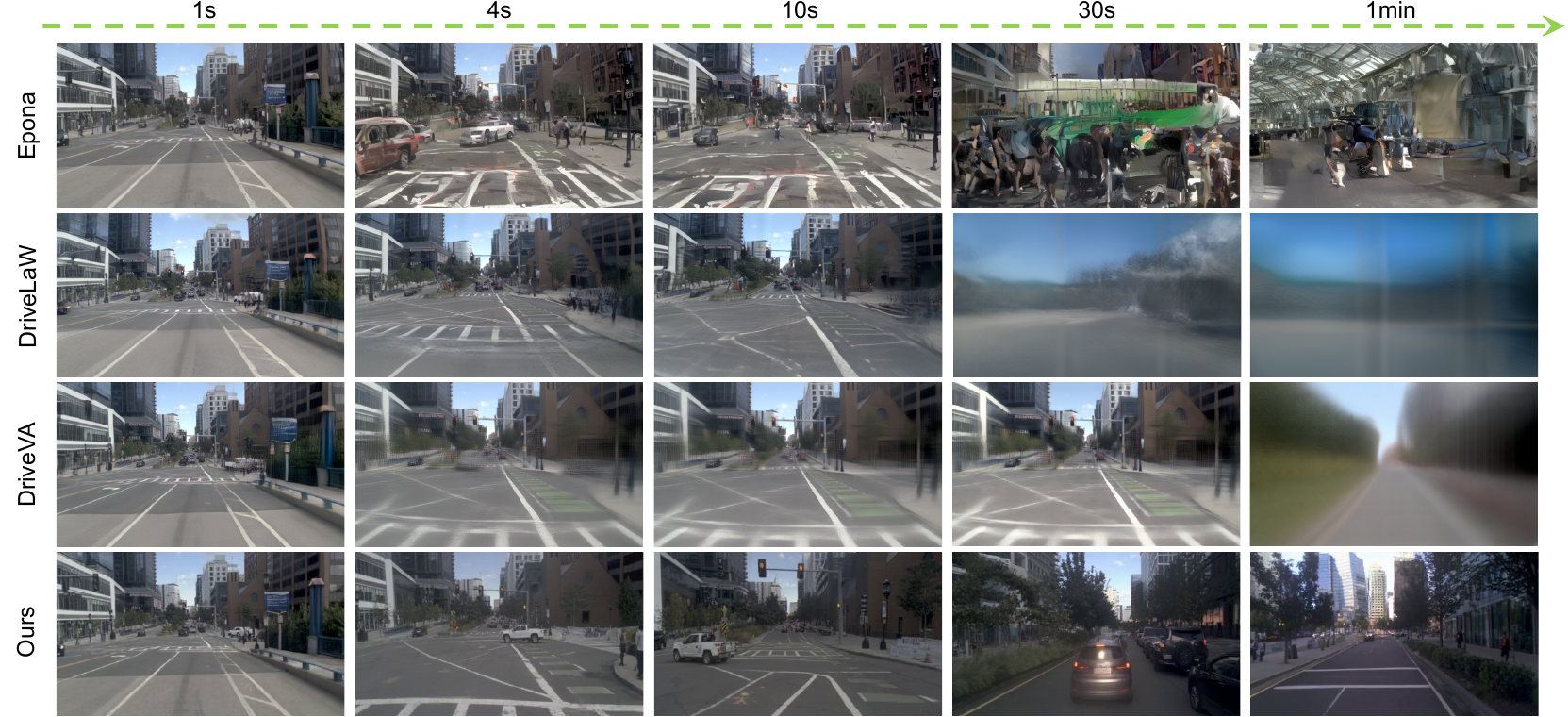}
\vspace{-3pt}
\caption{\textbf{Long-horizon world model generation.} Autoregressive video rollouts from 1 s to 1 min given the same observed history. Our ReWAM decodes predicted DINOv3 latents into video frames.}
\label{fig:long-video}
\end{figure}

\paragraph{Can implicit world representations support long-horizon simulation?}
Figure~\fignum{fig:long-video} compares one-minute action-conditioned autoregressive rollouts of world models, far beyond our 4-second training horizon. Our ReWAM world model renders implicit world latents as visually inspectable video and maintains scene consistency and visual stability, with its current world latent predictions fed to itself as the subsequent context. In contrast, the reconstruction-oriented autoencoder representation baselines Epona~\citep{epona}, DriveLaW~\citep{drivelaw}, and DriveVA~\citep{driveva} show drift or lose scene structure over time. This result points to foundation representations such as DINOv3~\citep{dinov3} as a promising basis for long-horizon driving simulators.

\textbf{Note:} \emph{We strongly encourage readers to refer to our Appendix and supplementary videos for additional experiments and qualitative results.}

\section{Related Work}
\label{sec:related}
Here, we focus on driving world models and joint world-action modeling, with a broader discussion of representations, generative architectures, and evaluation in \appref{app:related}.
\paragraph{World Models for Autonomous Driving.}
Driving world models learn how traffic scenes evolve, ranging from controllable video generation for simulation~\citep{gaia1,drivedreamer} to visual and structured forecasting for planning~\citep{drivewm,occworld,driveoccworld,wote}. World Action Models (WAMs) take a further step by learning future scenes alongside trajectories, allowing dense temporal supervision to shape action prediction~\citep{epona,driveva}. These approaches usually inherit the representation chosen for their particular architecture. Video WAMs use reconstruction-oriented autoencoder latents~\citep{epona,driveva}, whereas other planners predict implicit features or driving-specific occupancy and BEV states~\citep{law,occworld,driveoccworld,wote}. Reconstruction latents prioritize appearance, implicit features are difficult to inspect, and structured states encode task-specific spatial abstractions. Consequently, cross-system comparisons conflate representation with model design, leaving its effect on world modeling and planning unresolved.

\paragraph{Joint World-Action Modeling.}
In robotics, GR-1 and GR-2 jointly predict future images alongside actions~\citep{gr1,gr2}, UWM couples video and action diffusion~\citep{uwm}, and DreamZero and Cosmos Policy adapt pretrained video generators for control~\citep{dreamzero,cosmospolicy}. Across embodied and driving models, a key difference is whether an imagined future enters action generation at inference. In our terminology, imagine-then-execute (ITE) generates a future before predicting actions~\citep{unipi,drivelaw}. Imagine-while-execute (IWE) instead jointly denoises both streams, keeping imagined dynamics on the inference path~\citep{dreamzero,driveva}. Decoupled-imagine-execute (DIE) retains future-world supervision in training but predicts actions without an imagined future at inference~\citep{fastwam,universe}. ReWAM compares these interactions under a shared architecture, and proposes a new method to further improve the balance between planning performance and inference efficiency.

\section{Conclusion}
\label{sec:conclusion}
We introduce ReWAM, a unified framework that brings low-dimensional reconstruction latents, high-dimensional visual foundation features, and driving-specific BEV features into a common architecture for inverse dynamics model (IDM), world model (WM), and world-action model (WAM). This shared design enables controlled representation-centric comparisons of IDM action recovery, WM world-action consistency, and WAM planning. Across nine representations, the three tasks exhibit aligned trends and close empirical connections: image/video self-supervised representations perform best, while foundation representations consistently outperform reconstruction-oriented and BEV alternatives. ReWAM further makes implicit foundation-space predictions visually inspectable, providing a direct view of the dynamics modeled in these spaces. Beyond representation choice, we systematically compare world-action interaction paradigms and examine how world prediction affects both action generation and inference cost. This analysis motivates \emph{execute-then-imagine} (ETI), which directs world-dynamics supervision to action generation during training while retaining action-only inference. Overall, the DINOv3 configuration performs best across the three tasks. Its WAM reaches 91.6 PDMS on NAVSIM v1, 91.7 EPDMS on NAVSIM v2, and 39.3 EPDMS on \texttt{navhard}. The ETI variant reduces inference latency to 59 ms while retaining strong planning performance across these benchmarks. These results establish ReWAM as a general foundation and a strong candidate for future research on efficient, high-performing world-action models.

\subsection*{AI use statement}
We used an AI assistant primarily to polish the manuscript and, for selected sections, to draft English prose from section and subsection outlines written by the authors. It also assisted with literature lookup, occasional feedback on experimental analysis, and a small number of auxiliary testing and experimental scripts. The authors reviewed and revised the AI-assisted text, executed the experiments, and checked the code and results before including them in the paper. The authors take full responsibility for the final content.

\subsection*{Ethics statement}
This work studies autonomous-driving planning using recorded driving data and simulation-based benchmarks. Improved planning may benefit road safety, while errors in unfamiliar or challenging scenarios could affect driving decisions. Further safety evaluation would be needed before real-world use.

\subsection*{Reproducibility statement}
Section~\ref{sec:framework} describes the models and world-action interaction designs, and Section~\ref{sec:sota} presents the evaluation benchmarks and protocols. \appref{app:implementation} details the data processing, representation extraction, architecture, training configurations, and sampling procedures. \apprefs{app:ablations}{app:results} provide additional experiments and results. Code is publicly available on GitHub.

\FloatBarrier
\bibliography{references_revised}
\bibliographystyle{iclr2027_conference}

\clearpage
\appendix
\section{Implementation Details}
\label{app:implementation}

\subsection{Evaluation Details}
\label{app:evaluation-details}
IDM action recovery and WM world-action consistency are measured on \texttt{navtest}. WAM planning is scored on \texttt{navtest} under NAVSIM v1 and v2, and on \texttt{navhard} under the v2 two-stage protocol. For appearance-agnostic WM evaluation, the frozen IDM for the same representation reads predicted latents directly, without rendering and re-encoding images.

Latency is measured for the complete planning path, including the visual encoder, with batch size 1 in bfloat16 on a single NVIDIA A100 GPU. It excludes the RAE decoder because video decoding is not used for planning. Latencies for other methods are obtained by running their official code under the same hardware, batch size, and precision. Parameter counts include the visual encoder and all modules used by the planning path, but exclude the RAE decoder. For zero-shot transfer to nuScenes and Bench2Drive, we follow the official DriveVA implementation and evaluation settings without modification~\citep{driveva}, with no target-domain fine-tuning.

\subsection{Data and Task Protocols}
Training logs, including those used for WM pretraining, are strictly disjoint from evaluation logs. All three tasks sample video at 2 Hz, using the front camera (\texttt{CAM\_F0}) for image-based representations and all eight cameras for BEV. Images are undistorted and resized before encoding, with sequence-consistent color jitter and occasional Gaussian blur applied during training. We represent each future action as $(x,y,\psi)$ relative to the last observed ego pose, rather than as a displacement from the preceding waypoint. Predicted trajectories are converted to the NAVSIM scoring format for evaluation. Table~\tabnum{tab:app-data} summarizes how training data, model sequence lengths, and conditioning differ across tasks. IDM recovers actions from video alone, using the last historical frame as visual context. WM and WAM additionally receive the historical action trajectory, current ego state $(v_x,v_y,a_x,a_y)$, and driving command as clean context.

\begin{table}[htbp]
\centering\small
\begin{tabular}{llll}
\toprule
Task / stage & Training data & History / Future & Additional clean context \\
\midrule
IDM & NAVSIM \texttt{navtrain} & 1 / 8 frames & None \\
WM pretrain & nuPlan train & 4 / 8 frames & actions, ego state, command \\
WM fine-tune & NAVSIM \texttt{navtrain} & 4 / 8 frames & actions, ego state, command \\
WAM & NAVSIM \texttt{navtrain} & 4 / 8 frames & historical actions, ego state, command \\
\bottomrule
\end{tabular}
\caption{\textbf{Data protocols for the three tasks.}}
\label{tab:app-data}
\end{table}

\subsection{World Representations}
To compare world representations under a common modeling setup, we use frozen pretrained visual encoders and keep the MoT configuration fixed across the IDM, WM, and WAM variants, changing only the encoder and representation-specific tokenization (Table~\tabnum{tab:app-representations}). For foundation representations, we follow RAEv2~\citep{raev2}: each ViT encoder uses the same seven transformer layers and decoder design. Their latents are normalized using encoder statistics computed on nuPlan. The corresponding image RAE decoders each have 28 transformer blocks of width 1152 with 16 heads and are used only for visualizing implicit world latents. SD-VAE and DCAE use final encoder latents, as in common latent video generators. The BEV variant retains BEVFormer's native eight-camera input and final BEV grid. Because the grid is not aligned with pixels, the image-space RAE decoder cannot render BEV predictions as RGB video. A dedicated BEV-to-video decoder remains future work.

\begin{table}[htbp]
\centering\footnotesize
\setlength{\tabcolsep}{2.5pt}
\begin{tabular}{llllll}
\toprule
Representation & Model & Used layers & Camera/Frame & $C\times H\times W$ & Normalization \\
\midrule
DINOv3 & ViT-L/16 & 11,13,15,17,19,21,23 & 1C/1F & $1024\times17\times30$ & encoder stats \\
V-JEPA 2.1 & ViT-L/16 & 11,13,15,17,19,21,23 & 1C/4F & $1024\times17\times30$ & encoder stats \\
CLIP & ViT-L/14 & 11,13,15,17,19,21,23 & 1C/1F & $1024\times17\times30$ & encoder stats \\
SigLIP 2 & ViT-L/16 & 11,13,15,17,19,21,23 & 1C/1F & $1024\times17\times30$ & encoder stats \\
DA3 & ViT-L/14 & 11,13,15,17,19,21,23 & 1C/4F or 1C/9F & $1024\times17\times30$ & encoder stats \\
MoGe-2 & ViT-L/14 & 11,13,15,17,19,21,23 & 1C/1F & $1024\times17\times30$ & encoder stats \\
SD-VAE & KL-f8 & final encoder latents & 1C/1F & $16\times17\times30$ & fixed scale \\
DCAE & f32-c32 & final encoder latents & 1C/1F & $32\times9\times15$ & fixed scale \\
BEVFormer & R50-base & final BEV features & 8C/1F & $256\times32\times40$ & LN w/o affine \\
\bottomrule
\end{tabular}
\caption{\textbf{Processing configurations for different world representations.}}
\label{tab:app-representations}
\end{table}

\paragraph{Encoder-specific processing.}
Image encoders use $272\times480$-pixel inputs, except patch-14 models, which use dimensions divisible by 14 (MoGe-2 and DA3 use $238\times420$ pixels). V-JEPA 2.1 encodes four-frame clips with temporal tubelets of size two, so each latent token spans two consecutive frames. We design an untubelet decoder to linearly expand each tubelet token from $C$ to $2C$, reshape the two channel groups into temporally ordered per-frame tokens, and add learned frame embeddings before a shared 2D ViT decoder for per-frame reconstruction. SD-VAE groups $2\times2$ latent cells into each world token, while DCAE pads its input to $288\times480$ pixels so both dimensions are divisible by 32 as in its official implementation. DA3 receives no camera poses. History and future are encoded separately, with the first historical frame also included in the future clip as a common reconstruction reference. Reference tokens are excluded from future-world modeling. The BEV encoder retains its pretrained camera resolution. We crop its features to the near-ego region, spanning 0--40 m ahead and 16 m to either side. Output shapes and normalization are summarized in Table~\tabnum{tab:app-representations}.

\subsection{MoT--DDT Architecture}
\label{app:mot_ddt}
High-dimensional latents from visual foundation models make it costly to widen every layer of a Diffusion Transformer. For image generation, RAE addresses this with a standard-width DiT backbone and a shallow, wider DDT head~\citep{ddt,rae}. We adopt this depth-width split design for all representations. Notably, both the original DDT and RAE's wide-head variant model a single image-latent stream. To model world and action together, we extend the deep encoder and shallow decoder into parallel MoT experts~\citep{mot}. Each expert retains its own embeddings, attention projections, feed-forward layers, and output head. Within each block, world and action queries, keys, and values are projected to a common width and concatenated for masked attention, then returned to their respective streams. The encoder processes clean context alongside noisy future tokens. Its future-token states condition the wider decoders, where noisy world and action tokens interact again before separate heads predict future latents and trajectories. Table~\tabnum{tab:app-architecture} gives the shared dimensions. The same backbone yields IDM, WM, and WAM through task-specific tokens, masks, and losses (Secs.~\ref{sec:idm}--\ref{sec:wam}).

\begin{table}[htbp]
\centering\small
\begin{tabular}{llll}
\toprule
Stage & World Expert & Action Expert & World-Action Exchange \\
\midrule
Input & world latents $\to1024$-D & actions $\to512$-D & separate embeddings \\
Encoder & $10\times1024$ & $10\times512$ & joint masked attention at 1024-D \\
Bridge & world latents $\to1536$ & actions $\to1024$ & separate projections \\
Decoder & $2\times1536$ & $2\times1024$ & joint masked attention at 1536-D \\
Output & representation-latent head & 3-D action head & separate predictions \\
\bottomrule
\end{tabular}
\caption{\textbf{Shared MoT--DDT architecture.} World input and output projections adapt to each representation's latent dimension, while the experts exchange information at the listed attention widths.}
\label{tab:app-architecture}
\end{table}

Action tokens use one-dimensional rotary position embeddings (1D RoPE) to encode temporal order. Trajectory coordinates are normalized as $\bar{x}=2x/(50\,\mathrm{m})-1$, $\bar{y}=y/(10\,\mathrm{m})$, and $\bar{\psi}=\psi/(1.2\,\mathrm{rad})$, and predictions are mapped back to physical units to obtain executable driving waypoints. Ego state is standardized with training-set statistics, clipped to $[-5,5]$, and projected into a token. Driving commands and ego state serve as clean action-stream context rather than prediction targets.

\subsection{Training and Sampling}
\paragraph{Flow matching and sampling.}
The world and action experts predict clean future latents and normalized trajectories, respectively. During WAM training, we sample $u_w,u_a\sim\mathcal{U}(0,1)$ independently and apply the same time shift to obtain $\tau_j=5u_j/(1+4u_j)$ for $j\in\{w,a\}$. Let $x_w$ denote future world latents and $x_a$ normalized future actions. With independent Gaussian noise $\epsilon_j$, the noisy input is $x_{j,\tau_j}=(1-\tau_j)x_j+\tau_j\epsilon_j$. Following~\cite{raev2}, we reparameterize each x-prediction $\hat x_j$ to a velocity and compute its flow-matching loss as
\begin{equation}
\hat v_j=\frac{x_{j,\tau_j}-\hat x_j}{\max(\tau_j,0.05)},\qquad
v_j^*=\frac{x_{j,\tau_j}-x_j}{\max(\tau_j,0.05)},\qquad
\mathcal{L}_j=\operatorname{MSE}(\hat v_j,v_j^*).
\label{eq:app-flow-loss}
\end{equation}
The denominator is floored at $0.05$ during training. The three task objectives are $\mathcal{L}_{\mathrm{IDM}}=\mathcal{L}_a$, $\mathcal{L}_{\mathrm{WM}}=\mathcal{L}_w+\mathcal{L}_w^{\mathrm{base}}$, and $\mathcal{L}_{\mathrm{WAM}}=\mathcal{L}_w+5\mathcal{L}_a$. Here $\mathcal{L}_w^{\mathrm{base}}$ applies the same velocity MSE to an auxiliary WM prediction from the encoder following~\cite{raev2}. IDM keeps the world context clean ($\tau_w=0$) and samples $\tau_a$ with the shifted uniform rule. On the contrary, WM keeps actions clean ($\tau_a=0$) and draws $\tau_w$ from a shifted uniform distribution. At WAM inference, world and action generation each use Euler sampling from Gaussian noise by 3 denoising steps.

For the RAE decoders, we follow the reconstruction objective of RAE~\citep{rae}: $\mathcal{L}_{\mathrm{RAE}}=\ell_1+\mathrm{LPIPS}+0.75\lambda_{\mathrm{adv}}\mathcal{L}_{\mathrm{GAN}}$, where $\lambda_{\mathrm{adv}}$ adaptively balances the adversarial term.

\paragraph{Training schedules and optimization.}
Table~\tabnum{tab:app-training} summarizes the training recipes. We train RAE decoders on nuPlan before training the diffusion models. IDM is trained on NAVSIM \texttt{navtrain}. WM is pretrained on nuPlan and fine-tuned on \texttt{navtrain}, and WAM is initialized from the corresponding pretrained WM before its \texttt{navtrain} training. Within each task, the MoT training schedule is shared across representations.

\begin{table}[htbp]
\centering\footnotesize
\setlength{\tabcolsep}{3pt}
\begin{tabular}{llllll}
\toprule
Stage & Training data & Steps & Batch/GPU & Peak LR & Initialization \\
\midrule
RAE decoder & nuPlan train & 120k & 32 & $1\times10^{-4}$ & from scratch \\
IDM & NAVSIM \texttt{navtrain} & 30k & 16 & $2\times10^{-4}$ & from scratch \\
WM pretrain & nuPlan train & 60k & 16 & $2\times10^{-4}$ & from scratch \\
WM fine-tune & NAVSIM \texttt{navtrain} & 8k & 16 & $5\times10^{-5}$ & nuPlan WM \\
WAM & NAVSIM \texttt{navtrain} & 30k & 16 & $2\times10^{-4}$ & NAVSIM WM \\
\bottomrule
\end{tabular}
\caption{\textbf{Training schedules across representations.} Initializations from WM use the matching representation. Batch sizes are per GPU, and all stages use 8 NVIDIA A100 GPUs.}
\label{tab:app-training}
\end{table}

RAE decoders and their discriminators use AdamW with $(\beta_1,\beta_2)=(0.9,0.95)$ and zero weight decay. Decoder learning rates follow cosine decay after an 8k-step warmup, with EMA decay $0.9978$. The discriminator peak learning rate is $2\times10^{-4}$. IDM, WM, and WAM use Muon with momentum $0.95$ and Nesterov updates, while remaining parameters use AdamW with the same betas. These models use zero weight decay, linear learning-rate decay, and EMA decay $0.9995$. Their warmup lasts 10k steps, except for WM fine-tuning, which uses 1k steps. All stages use bfloat16 and gradient-norm clipping at $1.0$.

\subsection{Execute-then-Imagine Variants}
\label{app:eti}
\begin{figure}[htbp]
\centering
\includegraphics[pagebox=cropbox,width=0.8\linewidth]{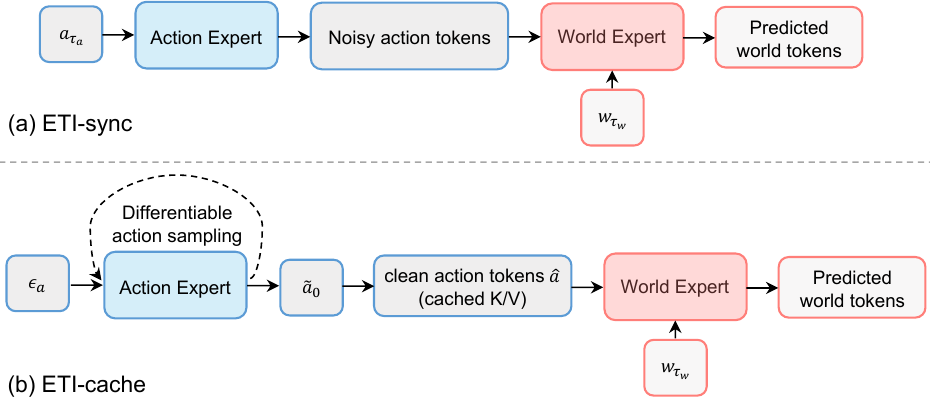}
\caption{\textbf{Training paths of ETI-sync and ETI-cache.} (a) ETI-sync passes noisy action tokens directly to the world expert. (b) ETI-cache rolls out clean action tokens, and caches their layerwise K/V for world denoising. Both variants use action-only planning inference.}
\label{fig:app-eti}
\end{figure}

Figure~\fignum{fig:app-eti} details the two ETI training variants. Both use the action-first asymmetric mask in Figure~\fignum[c-iii]{fig:framework}: future world tokens attend to future action tokens, while future action tokens cannot attend to future world tokens. Action prediction is therefore independent of future-world rollout, yet world-prediction supervision can propagate through the action tokens. Let $c$ denote the shared clean context, and let $\mathcal{A}$ and $\mathcal{W}$ denote the action and world experts, respectively.

\textbf{ETI-sync.} As illustrated in Figure~\fignum[a]{fig:app-eti}, ETI-sync processes independently noisy world tokens $w_{\tau_w}$ and action tokens $a_{\tau_a}$ in the same forward pass:
\begin{small}
\begin{equation}
\mathbf{a}^{\mathrm{sync}}=\mathcal{A}(a_{\tau_a},\tau_a;c),
\qquad
\widehat w_0^{\mathrm{sync}}=\mathcal{W}(w_{\tau_w},\tau_w;c,\mathbf{a}^{\mathrm{sync}}).
\label{eq:app-eti-sync}
\end{equation}
\end{small}Here $\mathbf{a}^{\mathrm{sync}}$ denotes the layerwise action tokens exposed to masked attention. Because $\tau_a$ and $\tau_w$ are sampled independently, world tokens interact with the current noisy action tokens throughout the shared MoT forward pass.

\textbf{ETI-cache.} Figure~\fignum[b]{fig:app-eti} shows the two-stage forward path of ETI-cache. A differentiable $K$-step Euler sampler first produces a self-predicted clean trajectory $\widetilde a_0$, with ($K=3$) matching the inference-time sampling schedule. This trajectory is embedded into clean action tokens and passed through the action expert again at $\tau_a=0$. The resulting layerwise keys and values form a fixed cache $\mathbf{a}^{\mathrm{cache}}$ for world denoising:
\begin{small}
\begin{equation}
\begin{aligned}
\widetilde a_0 &= \mathcal{S}_{\mathcal{A}}(\epsilon_a;c), \\
\mathbf{a}^{\mathrm{cache}} &= \operatorname{KV}\!\left[\mathcal{A}(\widetilde a_0,0;c)\right], \\
\widehat w_0^{\mathrm{cache}} &= \mathcal{W}(w_{\tau_w},\tau_w;c,\mathbf{a}^{\mathrm{cache}}).
\end{aligned}
\label{eq:app-eti-cache}
\end{equation}
\end{small}Here $\mathcal{S}_{\mathcal{A}}$ denotes action sampling driven by $\mathcal{A}$, and $\operatorname{KV}[\mathcal{A}(\cdot)]$ denotes the per-layer key/value tensors produced while the action expert processes the clean action tokens. ETI-cache retains the standard flow-matching loss for action prediction. Its additional rollout and cache path are not detached, allowing world-prediction supervision to reach the action expert through the clean action tokens. During planning inference, both ETI variants omit future-world prediction and run only the action path. The clean-action cache is constructed only when ETI-cache performs future-world prediction. We isolate this gradient path in \appref{app:eti-gradient}.

\subsection{Autoregressive World-Action Rollouts}
\label{app:rollout}
For the one-minute videos in Sec.~\ref{sec:discussions} (Figure~\fignum{fig:long-video}), the WM and WAM roll out in a feedback loop. The WAM starts from four observed frames at 2 Hz, recorded past actions, and the current ego state. It predicts a four-second trajectory, and the WM uses the first two seconds to generate the corresponding world latents. These latents guide the WAM's next plan, which in turn conditions the WM. Replanning from the generated scene keeps actions aligned with the evolving context, reducing the risk of rolling out implausible trajectories. We update the action history and ego state from each retained trajectory segment. The rollout advances in 30 two-second steps with a fixed ``straight'' command and uses no future ground-truth frames, actions, or ego states.

\section{Ablation Studies}
\label{app:ablations}
We first compare conventional reconstruction and video-generation metrics across world representations. We then examine architecture and training choices under the DINOv3 WAM setting and assess zero-shot transfer across representations. Unless noted, data, encoder, initialization, budget, losses, and evaluation follow Table~\tabnum{tab:app-training}.

\subsection{Reconstruction and Video Generation Quality across Representations}
\paragraph{Reconstruction quality.}
We evaluate the encoder--decoder reconstruction of each RGB-decodable representation on 8-second video clips from the nuPlan \texttt{val} split using PSNR and LPIPS (Table~\tabnum{tab:app-reconstruction}). These metrics quantify information preservation and decoder fidelity, but do not measure whether a latent space aligns with actions or supports planning.

\paragraph{Video generation quality.}
We further evaluate action-conditioned WM predictions on the same 8-second clips using FID and FVD between decoded predictions and ground-truth videos. FID measures frame-level distributional similarity, while FVD captures spatiotemporal quality. Both metrics depend on representation-specific reconstruction as well as predicted dynamics, and can therefore vary for reasons unrelated to planning. We report them as visual metrics complementary to the appearance-agnostic WM evaluation via world-action consistency in Sec.~\ref{sec:wm}.

\begin{table}[htbp]
\centering\footnotesize
\setlength{\tabcolsep}{2.5pt}
\resizebox{0.98\linewidth}{!}{%
\begin{tabular}{llcccccccc}
\toprule
Evaluation & Metric & DINOv3 & V-JEPA 2.1 & CLIP & SigLIP 2 & DA3 & MoGe-2 & SD-VAE & DCAE \\
\midrule
\multirow{2}{*}{Reconstruction} & PSNR (dB) $\uparrow$ & 28.67 & 24.84 & 26.14 & 26.50 & 29.74 & 32.05 & 30.29 & 28.17 \\
& LPIPS $\downarrow$ & 0.103 & 0.198 & 0.170 & 0.165 & 0.128 & 0.094 & 0.123 & 0.161 \\
\midrule
\multirow{2}{*}{Generation} & FID $\downarrow$ & 2.91 & 3.79 & 4.54 & 4.15 & 3.94 & 3.37 & 6.82 & 8.00 \\
& FVD $\downarrow$ & 29.31 & 47.59 & 40.38 & 37.71 & 31.92 & 23.01 & 60.37 & 71.58 \\
\bottomrule
\end{tabular}}
\caption{\textbf{Reconstruction and generation quality across world representations on nuPlan \texttt{val}.} Higher PSNR is better, while lower LPIPS, FID, and FVD are better. BEV is excluded because it has no RGB decoder.}
\label{tab:app-reconstruction}
\end{table}

Table~\tabnum{tab:app-reconstruction} shows no clear generation-quality ordering among foundation representation families, whose reconstruction quality also varies. Yet world models using visual foundation representations achieve substantially lower FID and FVD than the SD-VAE and DCAE variants, despite weaker reconstruction in several cases. Together with the WM world-action consistency results in Sec.~\ref{sec:wm}, this highlights the limitations of reconstruction-oriented latents for world-dynamics modeling.

\subsection{Standard MoT versus MoT--DDT}
Table~\tabnum{tab:app-mot-ablation} compares 12-block standard MoT (world/action widths 1152/576, attention width 1152) with the 10+2-block MoT--DDT in Table~\tabnum{tab:app-architecture}. DINOv3 tokens, objectives, time sampling, optimizer, and training schedule are matched. The MoT--DDT row is the main IWE result. MoT--DDT improves PDMS by 1.8 points and \texttt{navhard} EPDMS by 13.3 points with only 25M more parameters and 6 ms more inference latency. This gain is consistent with RAE's finding that high-dimensional representation latents benefit from a shallow, wide denoising head, which expands denoising capacity without widening the entire deep backbone~\citep{rae}.

\begin{table}[htbp]
\resizebox{0.99\linewidth}{!}{
\begin{tabular}{lccccc}
\toprule
Backbone & MoT Params (M) & Visual Encoder Params (M) & Latency (ms) & PDMS (v1) $\uparrow$ & EPDMS (navhard) $\uparrow$ \\
\midrule
Standard MoT & 370M & 303M & 208ms & 89.8 & 26.0 \\
MoT--DDT & 395M & 303M & 214ms & 91.6 & 39.3 \\
\bottomrule
\end{tabular}}
\caption{\textbf{MoT backbone ablation.} All non-architectural settings are matched. PDMS is measured on NAVSIM v1 \texttt{navtest}. EPDMS is measured on \texttt{navhard} under NAVSIM v2.}
\label{tab:app-mot-ablation}
\end{table}

\subsection{World-to-Action Gradient in ETI-cache}
\label{app:eti-gradient}
ETI-cache is designed to propagate world-prediction supervision into the action expert through its self-rolled clean-action cache. To isolate this path, we detach the fully constructed cache in Eq.~\eqnum{eq:app-eti-cache} before world denoising:
\begin{small}
\begin{equation}
\overline{\mathbf a}^{\mathrm{cache}}
=\operatorname{detach}\!\left(\mathbf a^{\mathrm{cache}}\right),
\qquad
\widehat w_0^{\mathrm{SG}}
=\mathcal W\!\left(w_{\tau_w},\tau_w;c,
\overline{\mathbf a}^{\mathrm{cache}}\right).
\label{eq:app-eti-stopgrad}
\end{equation}
\end{small}The two variants therefore have identical action rollouts, cache values, world conditioning, objectives, parameterization, and forward computation. Detaching blocks only the world-prediction gradient into the action expert, while direct action-prediction supervision remains unchanged.

We additionally compare with the variant with direct action rollout supervision but no world prediction. This variant retains the self-rolled future actions and supervises them with the ground-truth trajectory, while removing the future-world output and its supervision.

\begin{table}[htbp]
\centering\small
\setlength{\tabcolsep}{3pt}
\resizebox{0.96\linewidth}{!}{%
\begin{tabular}{lccccc}
\toprule
Variant & Future-world prediction & World-to-Action Gradient & PDMS (v1) $\uparrow$ & EPDMS (v2) $\uparrow$ & EPDMS (\texttt{navhard}) $\uparrow$ \\
\midrule
ETI-cache & Yes & Yes & \textbf{91.6} & \textbf{91.7} & \textbf{37.8} \\
ETI-cache (stop-grad) & Yes & No & 91.0 & 91.2 & 36.3 \\
ETI-cache (no-world) & No & No & 89.9 & 90.2 & 31.8 \\
\bottomrule
\end{tabular}}
\caption{\textbf{Effect of world-prediction supervision in ETI-cache.} We compare full ETI-cache, its stop-gradient variant, and direct rollout supervision variant.}
\label{tab:app-eti-gradient}
\end{table}
Table~\tabnum{tab:app-eti-gradient} shows that detaching the cache reduces planning performance despite identical forward computation, supporting the contribution of the world-to-action gradient. ETI-cache also outperforms the variant with only direct action rollout supervision across all three benchmarks, especially on \texttt{navhard}. With the action-generation architecture held fixed, these comparisons support the benefit of world-prediction supervision beyond an additional trajectory imitation loss.

\subsection{Timestep Coupling and Time Shift}
Independent sampling draws separate raw flow times from uniform distribution $u_w,u_a\sim\mathcal{U}(0,1)$ for the world and action experts, while shared sampling uses the same draw for both. Following the time-shift form in RAE~\citep{rae}, we map each draw to $\tau_j=su_j/[1+(s-1)u_j]$. Thus, $s=1$ leaves the uniform draw unchanged, while $s=5$ favors noisier states. Table~\tabnum{tab:app-time-ablation} shows modest performance differences, with independent sampling and $s=5$ performing best overall across \texttt{navtest} and \texttt{navhard}.

\begin{table}[htbp]
\centering\small
\begin{tabular}{lccc}
\toprule
Time sampling & Shift $s$ & PDMS on \texttt{navtest} (\%) $\uparrow$ & EPDMS on \texttt{navhard} (\%) $\uparrow$ \\
\midrule
Independent & 1 (no shift) & 91.0 & 36.9 \\
Independent & 5 & 91.6 & 39.3 \\
Shared & 5 & 91.6 & 37.5 \\
\bottomrule
\end{tabular}
\caption{\textbf{Effect of timestep sampling and time shift.} Independent sampling with $s=5$ is the default IWE configuration.}
\label{tab:app-time-ablation}
\end{table}

\subsection{Zero-Shot Representation Comparison on Bench2Drive}
\label{app:bench2drive-representations}
To test whether the representation trends generalize beyond nuPlan/NAVSIM, we evaluate all nine NAVSIM-trained WAM variants on Bench2Drive~\citep{bench2drive} without target-domain fine-tuning. We retain the representation-comparison settings from Sec.~\ref{sec:wam} and follow the zero-shot evaluation protocol in \appref{app:evaluation-details}. Table~\tabnum{tab:app-bench2drive-representations} reports L2 error and collision rate at 1, 2, and 3 seconds, together with their averages.

\begin{table}[htbp]
\centering\footnotesize
\setlength{\tabcolsep}{3pt}
\resizebox{\linewidth}{!}{%
\begin{tabular}{l*{9}{r}}
\toprule
Metric & DINOv3 & V-JEPA 2.1 & SigLIP 2 & CLIP & DA3 & MoGe-2 & SD-VAE & DCAE & BEVFormer \\
\midrule
L2 at 1 s (m) & 0.55 & \textbf{0.54} & 0.55 & 0.57 & 0.60 & 0.55 & 0.83 & 0.80 & 1.07 \\
L2 at 2 s (m) & 1.23 & \textbf{1.22} & 1.29 & 1.33 & 1.30 & 1.27 & 1.49 & 1.58 & 2.69 \\
L2 at 3 s (m) & \textbf{2.12} & 2.14 & 2.26 & 2.30 & 2.14 & 2.17 & 2.40 & 2.43 & 2.81 \\
Avg. L2 (m) & \textbf{1.30} & \textbf{1.30} & 1.37 & 1.40 & 1.35 & 1.33 & 1.58 & 1.60 & 2.19 \\
\midrule
Collision at 1 s (\%) & 0.95 & \textbf{0.83} & 0.94 & 0.94 & 0.99 & 0.98 & 1.90 & 2.14 & 2.01 \\
Collision at 2 s (\%) & 1.56 & \textbf{1.41} & 1.80 & 1.84 & 1.73 & 1.57 & 2.20 & 2.62 & 3.04 \\
Collision at 3 s (\%) & 2.42 & \textbf{2.15} & 2.94 & 2.88 & 2.66 & 2.49 & 3.08 & 3.75 & 3.82 \\
Avg. collision (\%) & 1.64 & \textbf{1.46} & 1.89 & 1.89 & 1.79 & 1.68 & 2.39 & 2.84 & 2.96 \\
\bottomrule
\end{tabular}}
\caption{\textbf{Zero-shot planning across representations on Bench2Drive.} Lower is better.}
\label{tab:app-bench2drive-representations}
\end{table}

As shown in Table~\tabnum{tab:app-bench2drive-representations}, image/video self-supervised representations remain strongest overall on Bench2Drive. DINOv3 and V-JEPA~2.1 tie for the lowest average L2 error, while V-JEPA~2.1 achieves the lowest average collision rate. Foundation representations outperform reconstruction and BEV alternatives on both average metrics, indicating that the main representation trends hold beyond nuPlan/NAVSIM.

\subsection{World Modeling Evaluation with a Shared IDM}
\label{app:shared-idm-evaluation}
The representation-specific IDMs used for WM evaluation in Table~\tabnum{tab:wm-alignment} may introduce bias due to differences in their action-recovery ability. We therefore use a shared frozen DINOv3-based IDM as a common action estimator across representations. Each model's predicted world latents are decoded into images and re-encoded by one frozen DINOv3 encoder before action recovery. The DINOv3 variant follows the same decode/re-encode path. BEV is excluded because its spatial features are not aligned with image pixels and have no RGB decoder for this conversion.

To test whether reconstruction differences along this path affect the shared estimator, we also evaluate a reconstruction reference. We encode and decode real future images using each representation, then apply the same DINOv3 encoder and IDM. Table~\tabnum{tab:app-shared-idm} compares reference and generated-future errors against the conditioning actions, following the Overall error definition in Table~\tabnum{tab:wm-alignment}.

\begin{table}[H]
\centering\small
\setlength{\tabcolsep}{8pt}
\begin{tabular}{lcc}
\toprule
Representation & Reconstruction-reference error $\downarrow$ & Generated-future error $\downarrow$ \\
\midrule
DINOv3 & 0.768 & \textbf{0.774} \\
V-JEPA 2.1 & 0.773 & 0.781 \\
SigLIP 2 & 0.779 & 0.806 \\
CLIP & 0.781 & 0.814 \\
DA3 & 0.770 & 0.803 \\
MoGe-2 & 0.761 & 0.800 \\
SD-VAE & 0.784 & 1.365 \\
DCAE & 0.798 & 1.466 \\
\bottomrule
\end{tabular}
\caption{\textbf{WM evaluation with a shared DINOv3-based IDM.} Overall action error (m). Reconstruction references and generated futures use the same current image and evaluator.}
\label{tab:app-shared-idm}
\end{table}

Table~\tabnum{tab:app-shared-idm} shows similar reconstruction-reference errors, suggesting that the DINOv3-based IDM is relatively insensitive to reconstruction differences and suitable as a shared action estimator. Image/video self-supervised representations achieve the lowest generated-future errors, while foundation representations substantially outperform SD-VAE and DCAE. These trends agree with the original results and show that representation advantages are not solely driven by differences among their individual IDMs.

\begin{figure}[htbp]
\centering
\includegraphics[width=\linewidth]{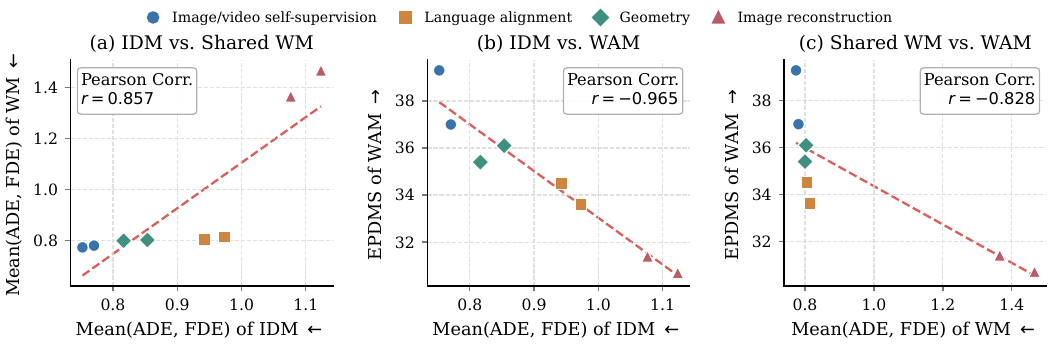}
\caption{\textbf{Cross-task relationships with a shared WM evaluator.} Pairwise comparisons of IDM Overall error, shared-IDM WM Overall error, and WAM \texttt{navhard} EPDMS across eight representations. Dashed lines show least-squares fits, and insets report Pearson correlation $r$.}
\label{fig:app-shared-correlations}
\end{figure}

Figure~\fignum{fig:app-shared-correlations} compares the three tasks across the same eight representations. Shared-IDM WM error remains positively associated with IDM error and negatively associated with WAM \texttt{navhard} EPDMS, preserving the aligned cross-task trends under a common WM evaluator.

\subsection{Controlled Comparison of Encoder Factors}
\label{app:encoder-factors}
The original representation comparison may conflate the effects of pretraining objectives with differences in encoder size, temporal context, spatial token count, and input modality. We therefore conduct a more controlled comparison across IDM, WM, and WAM by reducing these differences. Table~\tabnum{tab:app-controlled-encoders} summarizes the adjusted encoders. All foundation encoders use ViT-B backbones of approximately 86M parameters, bringing their capacity closer to the unchanged SD-VAE, DCAE, and BEVFormer encoders. Every encoder processes one frame at a time. V-JEPA~2.1 uses its single-frame embedding path with temporal patch size 1, and DA3 also encodes frames independently. The downstream history and prediction horizons remain aligned across representations.

All non-BEV representations use a $9\times15$ grid (135 tokens per frame). Spatial adaptive average pooling maps the $17\times30$ foundation features and grouped SD-VAE latents to this grid, while DCAE retains its native grid. Non-BEV encoders use a single front camera. BEVFormer retains its native eight-camera input and $32\times40$ grid (1,280 tokens) because its tokens describe ground-plane locations rather than image-plane patches. Task configurations and evaluation protocols follow Sec.~\ref{sec:framework}, including the representation-specific IDM readout for WM evaluation.

\begin{table}[H]
\centering\footnotesize
\setlength{\tabcolsep}{3pt}
\begin{tabularx}{\linewidth}{l >{\raggedright\arraybackslash}p{0.18\linewidth} l c >{\raggedright\arraybackslash}X l}
\toprule
Representation & \shortstack[l]{Pretraining\\objective} & Encoder size & \shortstack{Temporal\\context} & Tokenization per frame & Input modality \\
\midrule
DINOv3 & Image self-supervision & ViT-B/16, $\sim$86M & 1 frame & Pool to $9\times15$ (135) & 1 front camera \\[3pt]
V-JEPA 2.1 & Video predictive self-supervision & ViT-B/16, $\sim$86M & 1 frame & Pool to $9\times15$ (135) & 1 front camera \\[3pt]
SigLIP 2 & Language alignment supervision & ViT-B/16, $\sim$86M & 1 frame & Pool to $9\times15$ (135) & 1 front camera \\[3pt]
CLIP & Language alignment supervision & ViT-B/16, $\sim$86M & 1 frame & Pool to $9\times15$ (135) & 1 front camera \\[3pt]
DA3 & Geometry supervision & ViT-B/14, $\sim$86M & 1 frame & Pool to $9\times15$ (135) & 1 front camera \\[3pt]
MoGe-2 & Geometry supervision & ViT-B/14, $\sim$86M & 1 frame & Pool to $9\times15$ (135) & 1 front camera \\[3pt]
SD-VAE & Reconstruction supervision & KL-f8, $\sim$34M & 1 frame & Pool to $9\times15$ (135) & 1 front camera \\[3pt]
DCAE & Reconstruction supervision & f32-c32, $\sim$123M & 1 frame & Native $9\times15$ (135) & 1 front camera \\[3pt]
BEVFormer & Driving perception & R50-base, $\sim$48M & 1 frame & Native $32\times40$ (1,280) & 8 cameras \\[3pt]
\bottomrule
\end{tabularx}
\caption{\textbf{Encoder configurations for the controlled comparison.} Pooling denotes spatial adaptive average pooling.}
\label{tab:app-controlled-encoders}
\end{table}

\begin{table}[H]
\centering\footnotesize
\setlength{\tabcolsep}{3pt}
\resizebox{\linewidth}{!}{%
\begin{tabular}{l*{9}{r}}
\toprule
Metric & DINOv3 & V-JEPA 2.1 & SigLIP 2 & CLIP & DA3 & MoGe-2 & SD-VAE & DCAE & BEVFormer \\
\midrule
ADE (m) $\downarrow$ & \textbf{0.572} & 0.594 & 0.710 & 0.753 & 0.720 & 0.613 & 0.955 & 0.977 & 0.919 \\
FDE (m) $\downarrow$ & 0.941 & \textbf{0.936} & 1.189 & 1.204 & 0.983 & 1.030 & 1.227 & 1.270 & 1.383 \\
Overall (m) $\downarrow$ & \textbf{0.757} & 0.765 & 0.950 & 0.979 & 0.852 & 0.822 & 1.091 & 1.124 & 1.151 \\
\bottomrule
\end{tabular}}
\caption{\textbf{IDM action recovery under the controlled encoder settings.}}
\label{tab:app-controlled-idm}
\end{table}

\begin{table}[H]
\centering\footnotesize
\setlength{\tabcolsep}{3pt}
\resizebox{\linewidth}{!}{%
\begin{tabular}{l*{9}{r}}
\toprule
Metric & DINOv3 & V-JEPA 2.1 & SigLIP 2 & CLIP & DA3 & MoGe-2 & SD-VAE & DCAE & BEVFormer \\
\midrule
ADE (m) $\downarrow$ & \textbf{0.588} & 0.674 & 0.726 & 0.779 & 0.728 & 0.641 & 0.980 & 1.001 & 0.942 \\
FDE (m) $\downarrow$ & 0.939 & \textbf{0.927} & 1.213 & 1.240 & 0.990 & 1.059 & 1.262 & 1.319 & 1.446 \\
Overall (m) $\downarrow$ & \textbf{0.764} & 0.801 & 0.970 & 1.010 & 0.859 & 0.850 & 1.121 & 1.160 & 1.194 \\
\bottomrule
\end{tabular}}
\caption{\textbf{WM world-action consistency under the controlled encoder settings.}}
\label{tab:app-controlled-wm}
\end{table}

\begin{table}[H]
\centering\footnotesize
\setlength{\tabcolsep}{3pt}
\resizebox{\linewidth}{!}{%
\begin{tabular}{l*{9}{r}}
\toprule
Metric & DINOv3 & V-JEPA 2.1 & SigLIP 2 & CLIP & DA3 & MoGe-2 & SD-VAE & DCAE & BEVFormer \\
\midrule
PDMS (v1) $\uparrow$ & \textbf{91.5} & 91.3 & 90.0 & 89.6 & 90.4 & 90.2 & 88.6 & 88.4 & 89.0 \\
EPDMS (v2) $\uparrow$ & \textbf{91.4} & \textbf{91.4} & 90.3 & 89.9 & 91.0 & 90.8 & 89.1 & 88.9 & 88.8 \\
EPDMS (navhard) $\uparrow$ & \textbf{38.7} & 37.4 & 33.2 & 33.7 & 35.8 & 35.1 & 31.0 & 30.7 & 29.1 \\
\bottomrule
\end{tabular}}
\caption{\textbf{WAM planning under the controlled encoder settings.}}
\label{tab:app-controlled-wam}
\end{table}

Tables~\tabnum{tab:app-controlled-idm}--\tabnum{tab:app-controlled-wam} show modest changes under the adjusted settings, while the representation-family trends remain consistent with the main results. Image/video self-supervised representations remain strongest overall. Foundation representations retain a substantial advantage over SD-VAE, DCAE, and BEVFormer despite their reduced encoder capacity and token budget. Even with more tokens and camera views, BEVFormer remains well behind foundation representations. These results suggest that the advantages are not simply due to larger encoders, more tokens, or temporal context, supporting the importance of representation pretraining objectives for world-action modeling.

\section{Additional Experiments and Visualizations}
\label{app:results}
\subsection{NAVSIM v2 Results}
\label{app:results_v2}
Table~\tabnum{tab:app-navsim-v2} compares ReWAM with prior methods on NAVSIM v2 \texttt{navtest}. Both ReWAM variants reach 91.7 EPDMS, exceeding the scores of the listed methods. ETI-cache preserves this planning score while running $3.6\times$ faster than IWE at inference (Table~\tabnum{tab:interaction}).

\begin{table}[htbp]
\centering\scriptsize
\setlength{\tabcolsep}{2.2pt}
\resizebox{0.93\linewidth}{!}{%
\begin{tabular}{lcccccccccc}
\toprule
Method & NC & DAC & DDC & TLC & EP & TTC & LK & HC & EC & EPDMS \\
\midrule
\multicolumn{11}{l}{\textit{Traditional end-to-end methods}} \\
DiffusionDrive~\citep{diffusiondrive} & 98.2 & 95.9 & 99.4 & \underline{99.8} & 87.5 & 97.3 & 96.8 & \textbf{98.3} & 87.7 & 84.5 \\
DiffusionDriveV2~\citep{diffusiondrivev2} & 97.7 & 96.6 & 99.2 & \underline{99.8} & 88.9 & 97.2 & 96.0 & 97.8 & \textbf{91.0} & 87.5 \\
SparseDriveV2~\citep{sparsedrivev2} & 98.1 & 98.1 & 99.6 & \underline{99.8} & \textbf{91.1} & 97.3 & 96.9 & \underline{98.2} & 78.4 & 90.1 \\
WAM-Diff~\citep{wamdiff} & 99.0 & 98.4 & 99.3 & \textbf{99.9} & 87.0 & \underline{98.6} & 96.2 & 98.1 & 78.5 & 89.7 \\
\midrule
\multicolumn{11}{l}{\textit{World-action model methods}} \\
DriveWorld-VLA~\citep{driveworldvla} & 98.6 & \textbf{99.1} & 99.6 & \underline{99.8} & 87.4 & 97.9 & 97.0 & 97.8 & 78.6 & 86.8 \\
DreamerAD~\citep{dreamerad} & 98.0 & 97.2 & 99.5 & \underline{99.8} & 87.8 & 97.4 & 97.5 & \textbf{98.3} & 72.4 & 87.7 \\
Latent-WAM~\citep{latentwam} & 98.1 & 97.3 & 99.6 & \underline{99.8} & 87.7 & 97.3 & 97.6 & 98.1 & 87.3 & 89.3 \\
DriveFuture~\citep{drivefuture} & 98.8 & \textbf{99.1} & 99.6 & \textbf{99.9} & 86.6 & 98.4 & 96.4 & \textbf{98.3} & 74.8 & 89.9 \\
Discrete-WAM~\citep{discretewam} & 98.5 & 98.2 & \underline{99.7} & \underline{99.8} & \underline{90.5} & 97.9 & 97.2 & \textbf{98.3} & 78.1 & \underline{90.4} \\
\midrule
ReWAM (IWE) & \underline{99.1} & \underline{98.6} & \textbf{99.8} & \textbf{99.9} & 87.6 & \textbf{98.8} & \textbf{98.5} & \textbf{98.3} & 87.1 & \textbf{91.7} \\
ReWAM (ETI-cache) & \textbf{99.2} & \underline{98.6} & \underline{99.7} & \textbf{99.9} & 87.1 & \textbf{98.8} & \underline{98.3} & \textbf{98.3} & \underline{88.2} & \textbf{91.7} \\
\bottomrule
\end{tabular}}
\caption{\textbf{Planning comparison on NAVSIM v2 \texttt{navtest}.}}
\label{tab:app-navsim-v2}
\end{table}

\subsection{Zero-Shot Closed-Loop Evaluation on HUGSIM}
\label{app:hugsim}
We further evaluate ReWAM on HUGSIM~\citep{hugsim}, a photorealistic closed-loop simulator built from reconstructed real-world driving scenes. The simulator executes each predicted plan and returns updated observations for the next planning step. We compare ReWAM with DriveVLA-W0~\citep{drivevlaw0}, PWM~\citep{pwm}, and DriveVA~\citep{driveva}, using NAVSIM-trained models without target-domain fine-tuning. All methods use the same scenarios, controller, traffic seeds, and scoring protocol. The evaluation covers 436 scenarios from nuScenes (88), Waymo (108), KITTI-360 (113), and PandaSet (127).

\begin{table}[htbp]
\centering\small
\setlength{\tabcolsep}{3pt}
\resizebox{\linewidth}{!}{%
\begin{tabular}{l*{11}{c}}
\toprule
\multirow{2}{*}{Method} & \multirow{2}{*}{NC $\uparrow$} & \multirow{2}{*}{DAC $\uparrow$} & \multirow{2}{*}{TTC $\uparrow$} & \multirow{2}{*}{Comfort $\uparrow$} & \multirow{2}{*}{PDMS $\uparrow$} & \multirow{2}{*}{RC $\uparrow$} & \multicolumn{5}{c}{HD-Score $\uparrow$} \\
\cmidrule(lr){8-12}
 & & & & & & & Easy & Medium & Hard & Extreme & Avg. \\
\midrule
DriveVLA-W0 & 42.15 & 92.63 & 32.51 & \textbf{78.63} & 40.36 & 40.94 & 52.65 & 36.22 & 24.43 & 12.82 & 31.11 \\
PWM & 42.34 & 90.89 & 31.52 & 72.21 & 35.63 & 39.86 & 55.26 & 34.74 & 22.19 & 10.45 & 30.00 \\
DriveVA & 54.64 & 92.37 & 52.48 & 77.62 & 51.25 & 50.91 & 74.04 & 46.20 & 23.79 & 12.63 & 38.44 \\
\midrule
ReWAM & \textbf{66.31} & \textbf{95.14} & \textbf{59.11} & 75.46 & \textbf{55.40} & \textbf{55.07} & \textbf{77.21} & \textbf{51.65} & \textbf{29.44} & \textbf{13.58} & \textbf{42.46} \\
\bottomrule
\end{tabular}}
\caption{\textbf{Zero-shot closed-loop driving on HUGSIM.} All scores use a 0--100 scale, and higher is better. RC denotes route completion, and HD-Score denotes HUGSIM Driving Score.}
\label{tab:app-hugsim}
\end{table}

As shown in Table~\tabnum{tab:app-hugsim}, ReWAM achieves the highest PDMS, RC, and overall HD-Score among the compared methods, and leads in HD-Score at every difficulty level. These results extend the open-loop zero-shot findings in Sec.~\ref{sec:discussions} to closed-loop driving.

\subsection{Quantitative Evaluation of Long-Horizon Rollouts}
\label{app:long-horizon-evaluation}
We also quantitatively evaluate 60-second autoregressive rollouts on 300 sequences randomly sampled from the 136 nuPlan test logs included in \texttt{navtest}. These logs are disjoint from training logs. We measure performance in selected 8-second windows at 2 Hz, with time measured from the end of the observed history. The ReWAM rollout procedure is detailed in \appref{app:rollout}.

\paragraph{Video generation quality.}
Table~\tabnum{tab:app-long-horizon-video} reports FID and FVD~\citep{fid,fvd} for ReWAM and Epona~\citep{epona}, DriveLaW~\citep{drivelaw}, and DriveVA~\citep{driveva}. All methods start from the same observed history and subsequently use their own generated visual context. External baselines perform analogous autoregressive rollouts based on their original generation procedures.

\begin{table}[htbp]
\centering\small
\setlength{\tabcolsep}{4pt}
\begin{tabular*}{0.96\linewidth}{@{\extracolsep{\fill}}ll*{5}{r}@{}}
\toprule
Method & Metric & 0--8 s & 8--16 s & 16--24 s & 32--40 s & 52--60 s \\
\midrule
Epona & FID $\downarrow$ & 9.2 & 46.8 & 158.9 & 174.2 & 173.0 \\
Epona & FVD $\downarrow$ & 85.6 & 198.5 & 220.5 & 241.3 & 244.7 \\
\midrule
DriveLaW & FID $\downarrow$ & 7.8 & 73.2 & 145.2 & 137.8 & 151.5 \\
DriveLaW & FVD $\downarrow$ & 77.4 & 216.9 & 230.4 & 239.2 & 236.3 \\
\midrule
DriveVA & FID $\downarrow$ & 6.9 & 68.5 & 122.8 & 128.4 & 126.6 \\
DriveVA & FVD $\downarrow$ & 70.6 & 193.8 & 217.0 & 225.2 & 219.3 \\
\midrule
ReWAM-DINOv3 & FID $\downarrow$ & \textbf{3.4} & \textbf{4.9} & \textbf{5.2} & \textbf{5.3} & \textbf{6.0} \\
ReWAM-DINOv3 & FVD $\downarrow$ & \textbf{31.0} & \textbf{37.9} & \textbf{42.1} & \textbf{40.4} & \textbf{42.5} \\
\bottomrule
\end{tabular*}
\caption{\textbf{Long-horizon video generation quality.} Each column covers an 8-second window (16 frames) after the observed history. Lower is better.}
\label{tab:app-long-horizon-video}
\end{table}

Table~\tabnum{tab:app-long-horizon-video} shows that ReWAM achieves lower FID and FVD than the external baselines across all evaluated windows, with substantially less degradation over time. This agrees with the qualitative observations in Figure~\fignum{fig:long-video} and the supplementary video \textcolor{scholarblue}{\path{long_horizon.mp4}}.

\paragraph{World-action consistency.}
To quantify action following and error accumulation, we compare DINOv3, DCAE, and SD-VAE within ReWAM under the same ground-truth action conditions from \texttt{navtest}. Some external baselines do not support this conditioning. Each model retains its own generated visual context after the observed history, with shared commands, ego states, and rollout settings. Actions are recovered using the shared DINOv3-based IDM protocol in \appref{app:shared-idm-evaluation}. Table~\tabnum{tab:app-long-horizon-consistency} reports the Overall error defined in Table~\tabnum{tab:wm-alignment}, averaged over local IDM evaluations within each 8-second window. Real-video readout provides a reference.

\begin{table}[H]
\centering\small
\setlength{\tabcolsep}{4pt}
\begin{tabular*}{0.96\linewidth}{@{\extracolsep{\fill}}l*{5}{r}@{}}
\toprule
World representation & 0--8 s & 8--16 s & 16--24 s & 32--40 s & 52--60 s \\
\midrule
DINOv3 & \textbf{0.733} & \textbf{0.754} & \textbf{0.749} & \textbf{0.759} & \textbf{0.771} \\
DCAE & 1.482 & 2.576 & 4.192 & 4.305 & 4.206 \\
SD-VAE & 1.341 & 2.180 & 4.097 & 4.425 & 4.501 \\
\midrule
Real-video reference & 0.699 & 0.733 & 0.721 & 0.740 & 0.747 \\
\bottomrule
\end{tabular*}
\caption{\textbf{Long-horizon world-action consistency within ReWAM.} Overall action error (m) using a shared IDM, with lower values indicating better action following.}
\label{tab:app-long-horizon-consistency}
\end{table}

As shown in Table~\tabnum{tab:app-long-horizon-consistency}, DINOv3 maintains action errors close to the real-video reference throughout the rollouts, while DCAE and SD-VAE show much larger increases. These results support DINOv3's advantages in long-horizon generation and action following.

\subsection{City-Disjoint Generalization}
\label{app:city-disjoint}
To evaluate generalization to locations absent from nuPlan/NAVSIM training, we construct a city-disjoint split using Las Vegas, Pittsburgh, and Singapore for training and holding out Boston for evaluation. We retrain IDM, WM, and WAM for DINOv3, SigLIP~2, DA3, SD-VAE, and BEVFormer, representing the five representation families. Task configurations and evaluation protocols follow Sec.~\ref{sec:framework}. Tables~\tabnum{tab:app-city-idm} and~\tabnum{tab:app-city-wm} report IDM and WM results on the Boston-only \texttt{navtest} subset. Table~\tabnum{tab:app-city-wam} reports WAM planning on the Boston-only subsets of \texttt{navtest} and \texttt{navhard}.

\begin{table}[htbp]
\centering\small
\setlength{\tabcolsep}{4pt}
\begin{tabular*}{0.96\linewidth}{@{\extracolsep{\fill}}l*{5}{r}@{}}
\toprule
Metric & DINOv3 & SigLIP 2 & DA3 & SD-VAE & BEVFormer \\
\midrule
ADE (m) $\downarrow$ & \textbf{0.583} & 0.814 & 0.794 & 1.101 & 1.220 \\
FDE (m) $\downarrow$ & \textbf{0.942} & 1.315 & 1.197 & 1.355 & 1.391 \\
Overall (m) $\downarrow$ & \textbf{0.763} & 1.065 & 0.996 & 1.228 & 1.306 \\
\bottomrule
\end{tabular*}
\caption{\textbf{IDM action recovery on the Boston-only \texttt{navtest} subset.}}
\label{tab:app-city-idm}
\end{table}

\begin{table}[htbp]
\centering\small
\setlength{\tabcolsep}{4pt}
\begin{tabular*}{0.96\linewidth}{@{\extracolsep{\fill}}l*{5}{r}@{}}
\toprule
Metric & DINOv3 & SigLIP 2 & DA3 & SD-VAE & BEVFormer \\
\midrule
ADE (m) $\downarrow$ & \textbf{0.610} & 0.830 & 0.813 & 1.171 & 1.286 \\
FDE (m) $\downarrow$ & \textbf{0.973} & 1.354 & 1.209 & 1.383 & 1.450 \\
Overall (m) $\downarrow$ & \textbf{0.792} & 1.092 & 1.011 & 1.277 & 1.368 \\
\bottomrule
\end{tabular*}
\caption{\textbf{WM world-action consistency on the Boston-only \texttt{navtest} subset.}}
\label{tab:app-city-wm}
\end{table}

\begin{table}[htbp]
\centering\small
\setlength{\tabcolsep}{4pt}
\begin{tabular*}{0.96\linewidth}{@{\extracolsep{\fill}}l*{5}{r}@{}}
\toprule
Metric & DINOv3 & SigLIP 2 & DA3 & SD-VAE & BEVFormer \\
\midrule
PDMS (v1) $\uparrow$ & \textbf{89.9} & 88.3 & 88.8 & 86.1 & 85.9 \\
EPDMS (v2) $\uparrow$ & \textbf{90.2} & 88.4 & 89.0 & 86.5 & 86.3 \\
EPDMS (navhard) $\uparrow$ & \textbf{37.6} & 31.9 & 33.2 & 27.7 & 27.4 \\
\bottomrule
\end{tabular*}
\caption{\textbf{WAM planning on the Boston-only \texttt{navtest} and \texttt{navhard} subsets.}}
\label{tab:app-city-wam}
\end{table}

As shown in Tables~\tabnum{tab:app-city-idm}--\tabnum{tab:app-city-wam}, DINOv3 remains strongest across action recovery, world-action consistency, and planning. Foundation representations consistently outperform SD-VAE and BEVFormer. These aligned trends persist when evaluation locations are excluded from nuPlan/NAVSIM training, supporting the generalization of the representation trends to held-out locations.

\begin{figure}[H]
\centering
\includegraphics[pagebox=cropbox,width=\linewidth]{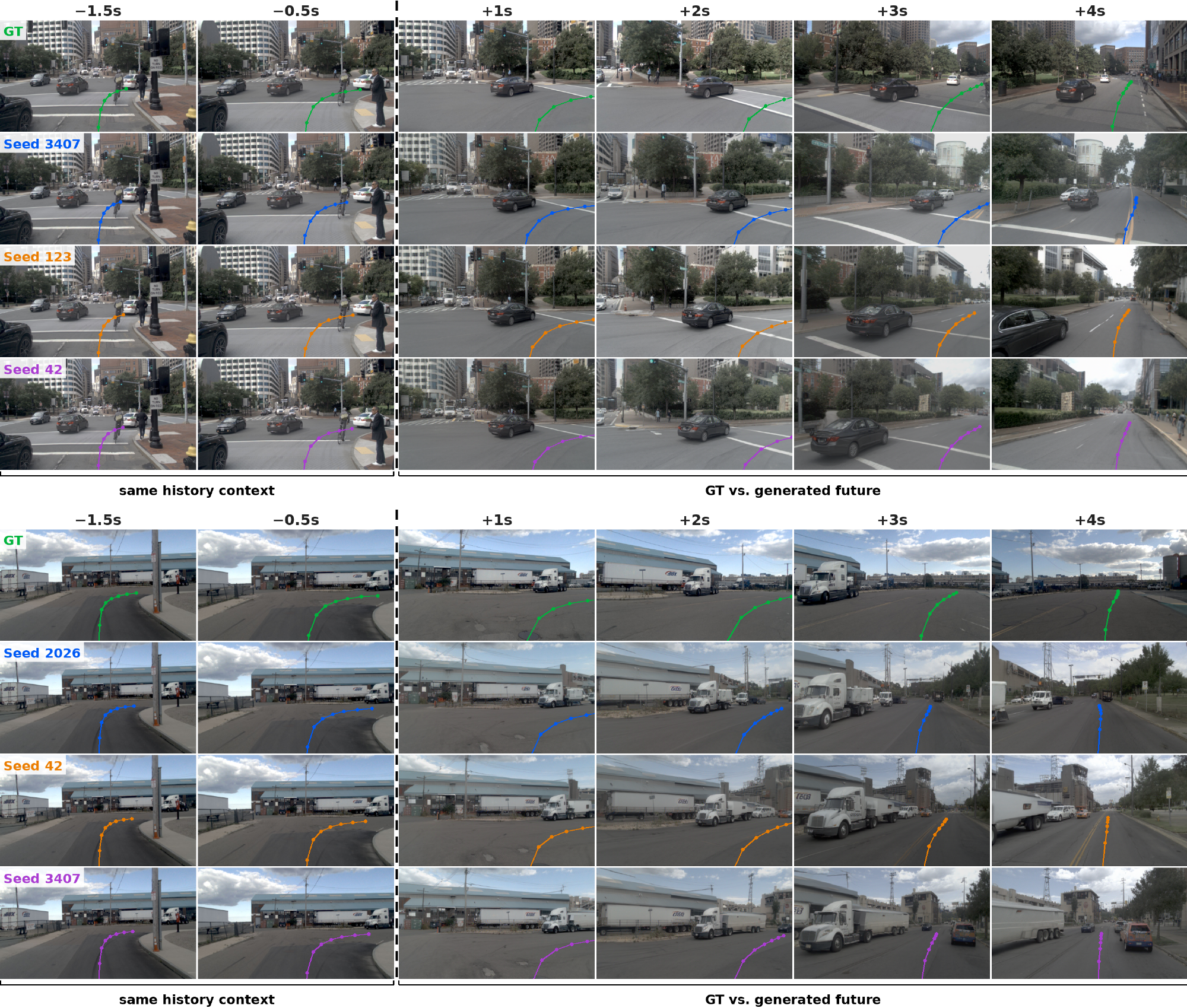}
\caption{\textbf{Future predictions at held-out Boston locations.} Ground-truth futures and ReWAM predictions from the same observed history with different sampling noise seeds. Colored curves show the corresponding action trajectories.}
\label{fig:app-city-futures}
\end{figure}

Figure~\fignum{fig:app-city-futures} compares ground-truth futures with ReWAM predictions on held-out Boston scenes. With the observed history fixed, different sampling noise seeds produce different plausible future videos and action trajectories. The generated futures differ from the recorded ground truth, illustrating diverse predictions at locations absent from nuPlan/NAVSIM training. We recommend watching \textcolor{scholarblue}{\path{unseen_boston_cases_multi_seed.mp4}} in the supplementary materials for better visualization.

\subsection{Additional Visualizations}
\label{app:additional-visualizations}
\begin{figure}[htbp]
\centering
{\small\textbf{(a)}}\par\vspace{1pt}
\includegraphics[width=0.96\linewidth]{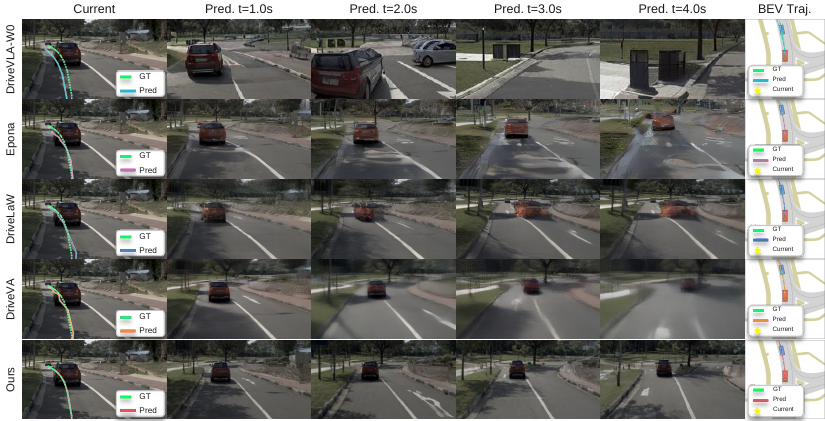}\par\vspace{1pt}
{\small\textbf{(b)}}\par\vspace{1pt}
\includegraphics[width=0.96\linewidth]{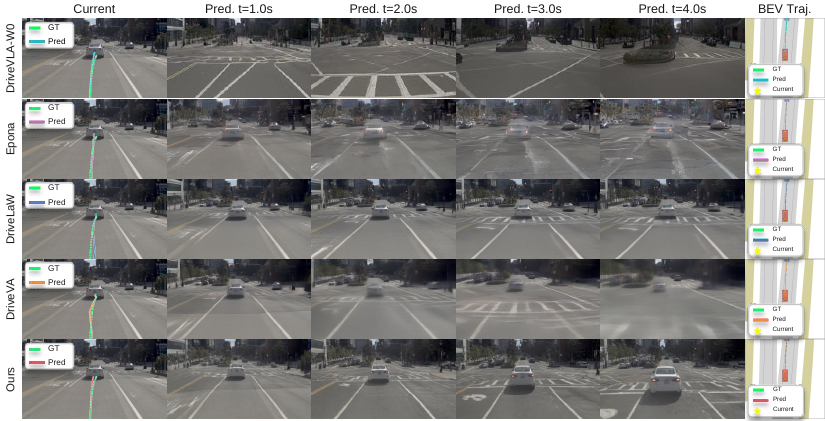}
\caption{\textbf{More world-action consistency cases.} Predicted (solid) and ground-truth (dashed) trajectories are projected onto the current frame and shown in BEV alongside generated future frames.}
\label{fig:app-wa-consistency}
\end{figure}

\paragraph{More world-action consistency cases.}
Figure~\fignum{fig:app-wa-consistency} presents additional challenging cases in the format of Figure~\fignum{fig:sota-world-action}, with DriveVLA-W0~\citep{drivevlaw0} as an additional WAM baseline. Pairing predicted future frames with planned trajectories makes agreement between the generated ego motion, surrounding traffic, and actions directly inspectable. \emph{We strongly recommend watching \textcolor{scholarblue}{\texttt{consistent\_world\_action.mp4}} in the supplementary materials to better visualize world-action consistency over time.}

\vspace{-8pt}

\begin{figure}[htbp]
\centering
\includegraphics[pagebox=cropbox,width=\linewidth]{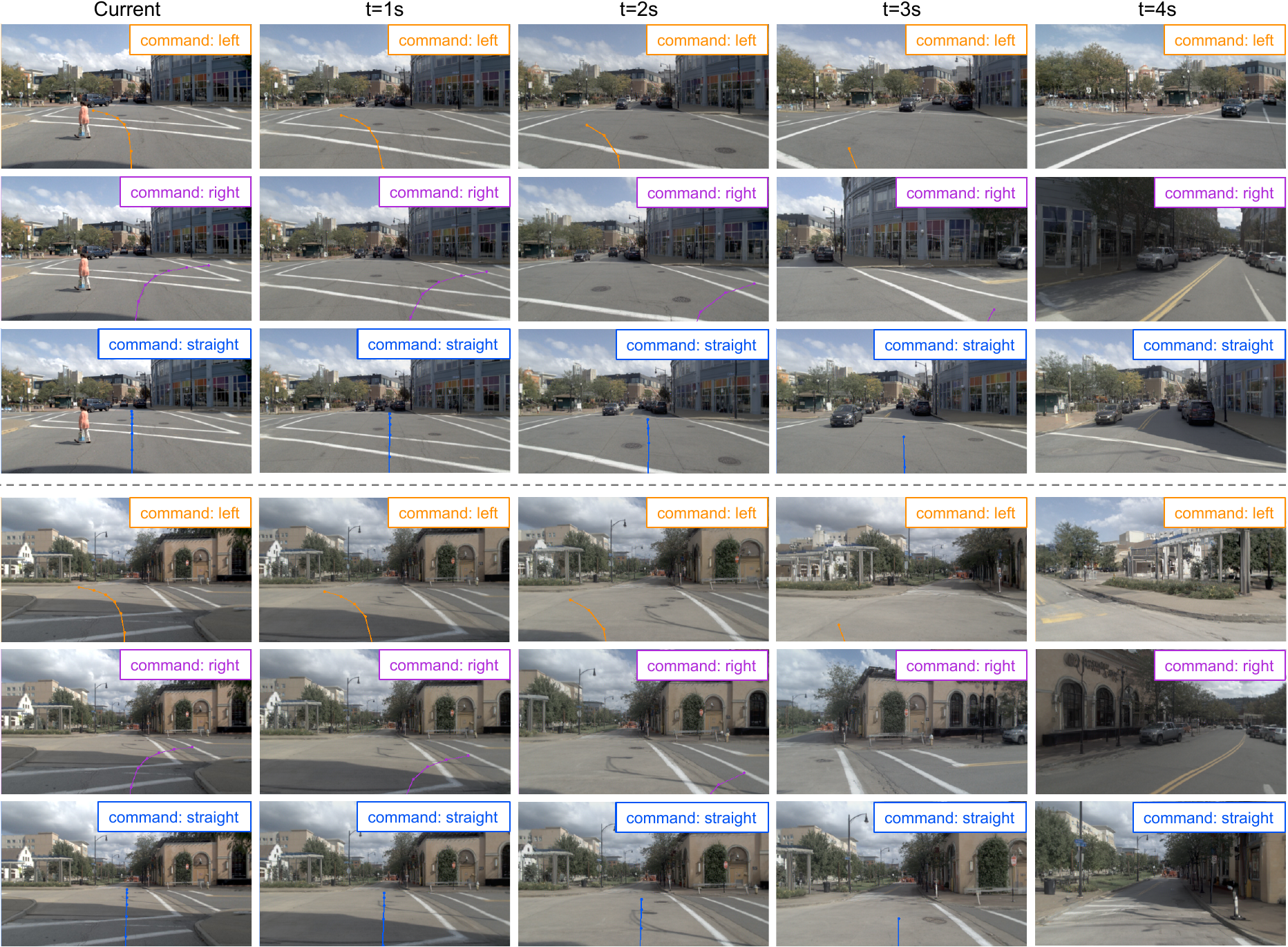}
\caption{\textbf{Counterfactual world-action rollouts.} Alternative driving commands generate paired action trajectories and future frames from the same visual context.}
\label{fig:app-counterfactual}
\end{figure}

\paragraph{Counterfactual reasoning.}
Figure~\fignum{fig:app-counterfactual} varies the driving command while holding the current visual context fixed. By alternating among left, right, and straight commands across rollouts, we observe the action trajectories and generated future frames evolve together consistently: the ego motion reflected across successive frames follows the alternative command as well as the corresponding planned path. This command-world-action agreement shows potential for simulating command-conditioned world-action rollouts. \emph{We recommend watching \textcolor{scholarblue}{\texttt{counterfactual\_imagination.mp4}} in the supplementary materials for better visualization.}

\begin{figure}[htbp]
\centering
\includegraphics[pagebox=cropbox,width=\linewidth]{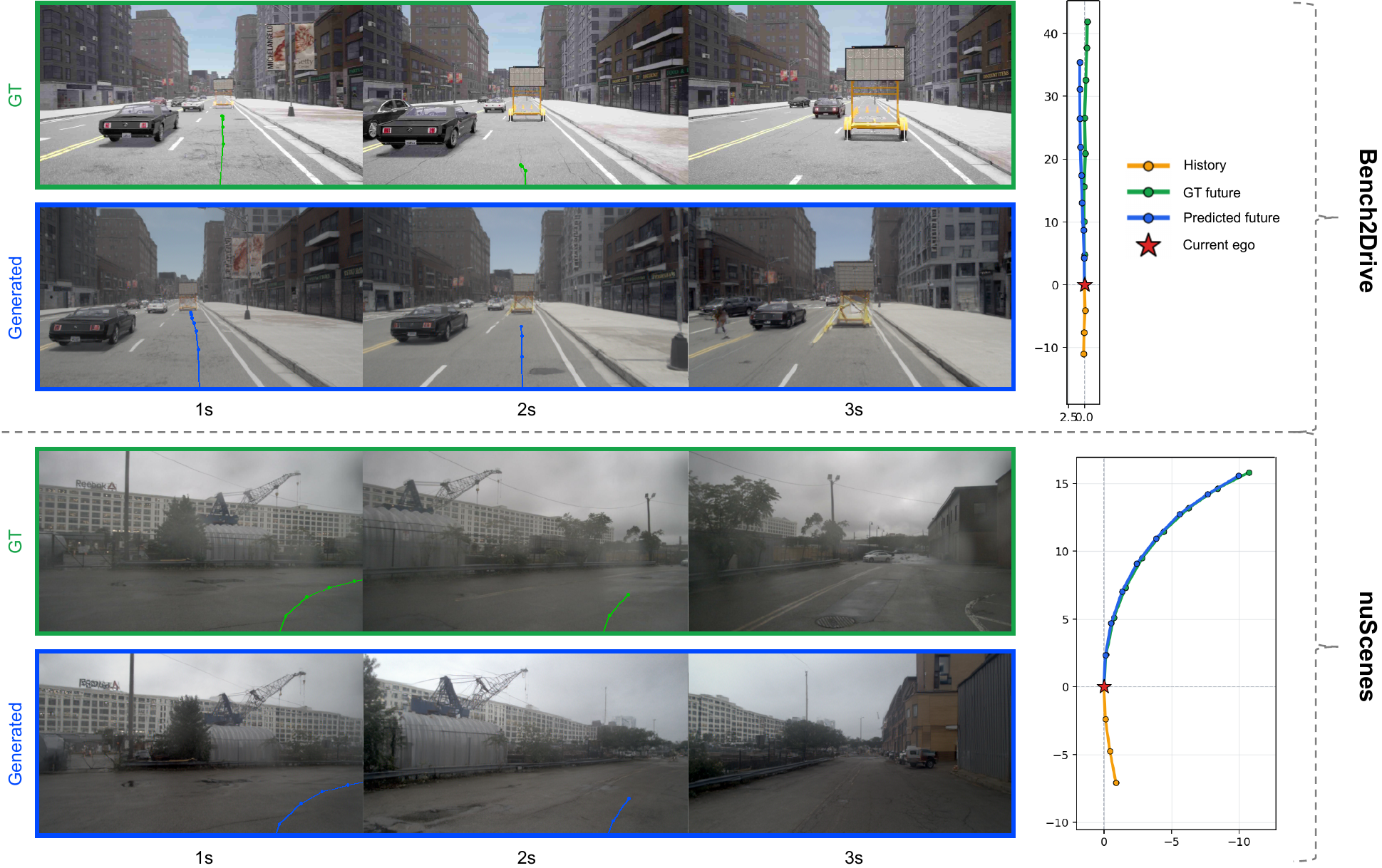}
\caption{\textbf{Zero-shot world-action rollouts.} Ground-truth and generated futures with action trajectories on Bench2Drive (top) and nuScenes (bottom).}
\label{fig:app-zero-shot}
\end{figure}

\vspace{-10pt}
\paragraph{Zero-shot transfer.}
Figure~\fignum{fig:app-zero-shot} complements Table~\tabnum{tab:zero-shot} with zero-shot world-action rollouts on Bench2Drive and nuScenes. These results further illustrate ReWAM's strong generalization to unseen driving domains.

\paragraph{Additional video results.}
The supplementary materials include four videos. \textcolor{scholarblue}{\path{consistent_world_action.mp4}} shows additional joint predictions with strong world-action consistency. \textcolor{scholarblue}{\path{counterfactual_imagination.mp4}} shows alternative command-conditioned rollouts. \textcolor{scholarblue}{\path{long_horizon.mp4}} extends Figure~\fignum{fig:long-video} with up to one minute of autoregressive world-video generation compared against prior methods. In this comparison, ReWAM maintains the most stable visual content and the most plausible world dynamics throughout the rollout. \textcolor{scholarblue}{\path{unseen_boston_cases_multi_seed.mp4}} shows future videos and action trajectories from different sampling noise seeds at held-out Boston locations. \emph{We recommend watching these videos to inspect temporal behavior beyond the still figures.}

\section{Extended Related Work}
\label{app:related}
\paragraph{Visual Representations for World States.}
A world state inherits the priorities of its visual encoder. Image self-supervision produces transferable features in DINOv2 and DINOv3~\citep{dinov2,dinov3}, while V-JEPA 2 and 2.1 learn predictive representations from video~\citep{vjepa2,vjepa21}. Language-aligned encoders such as CLIP and SigLIP 2 emphasize cross-modal semantics~\citep{clip,siglip2}. Depth Anything 3 and MoGe-2 instead target scene geometry~\citep{da3,moge2}. Reconstruction-oriented autoencoders such as SD-VAE and DCAE prioritize faithful visual compression~\citep{ldm,dcae}, whereas BEVFormer constructs a driving-specific bird's-eye-view state from camera observations~\citep{bevformer}. These objectives provide distinct candidates for world prediction, motivating a controlled comparison of IDM action recovery, WM world-action consistency, and WAM planning.

\paragraph{High-Level Representations in Generation.}
Pretrained visual features can enter generative modeling through different paths. VA-VAE aligns its autoencoder latent with a vision foundation model~\citep{vavae}, while REPA aligns intermediate denoiser features with frozen image representations~\citep{repa}. VideoREPA distills relations from a video understanding model into a text-to-video generator~\citep{videorepa}, and REG denoises a pretrained class token alongside image latents~\citep{reg}. RAEs instead make frozen encoder features the diffusion space and learn a decoder back to images~\citep{rae,raev2}, an approach subsequently scaled to text-to-image generation~\citep{raet2i}. Together, these works establish multiple ways to use high-level features for generation. Our focus is how the choice of world representation affects action-relevant prediction and driving planning.

\paragraph{Generative Architectures.}
Diffusion models progressed from pixel-space denoising to latent generation and transformer backbones~\citep{ddpm,ldm,dit}, and were extended to video~\citep{videodiffusion}. Flow matching provides a continuous-time training formulation~\citep{flowmatching}. For multimodal modeling, MoT assigns modality-specific transformer parameters while retaining attention across the full sequence~\citep{mot}. DDT separates condition encoding from velocity decoding~\citep{ddt}. Drawing on it, RAE attaches a shallow, wide DDT head to a base DiT for high-dimensional representation latents~\citep{rae}. Autoregressive models offer another route: VideoGPT predicts discrete video tokens~\citep{videogpt}, iVideoGPT interleaves visual, action, and reward tokens for interactive prediction~\citep{ivideogpt}, and DrivingWorld combines next-state and next-token prediction for driving video~\citep{drivingworld}. ReWAM builds on MoT and the RAE-style head to model world and action tokens with different dimensions.

\paragraph{Driving World Models and Planning.}
Driving world models span simulation and planning. GAIA-1, DriveDreamer, and Vista generate controllable future video~\citep{gaia1,drivedreamer,vista}, while DriveArena closes the simulation loop by feeding generated observations to a driving agent~\citep{drivearena}. For planning, OccWorld and Drive-OccWorld predict occupancy~\citep{occworld,driveoccworld}, whereas Drive-WM evaluates candidate trajectories through generated multiview futures~\citep{drivewm}. MaskGWM augments video diffusion with masked reconstruction~\citep{maskgwm}. Recent latent approaches introduce other priors. World4Drive uses vision-foundation features for trajectory generation and selection~\citep{world4drive}. Drive-JEPA adapts video-predictive features for a trajectory planner~\citep{drivejepa}, while Latent-WAM distills geometric knowledge into compact autoregressive world states~\citep{latentwam}. DriveDreamer-Policy jointly generates depth, video, and actions~\citep{drivedreamerpolicy}. These systems establish several world-state choices, yet differences in architecture and training obscure what the representation itself contributes to prediction and planning.

\paragraph{Embodied World-Action Models.}
In robotics, UniPi generates a future video plan before extracting actions~\citep{unipi}, and Video Policy trains video and action generation together to recover robot policies from imagined behavior~\citep{videopolicy}. GR-1 predicts future images alongside actions, and GR-2 extends video pretraining to subsequent video-and-action finetuning~\citep{gr1,gr2}. UWM uses separate video and action diffusion times to support forward and inverse dynamics within one model~\citep{uwm}. DreamZero jointly models future video and actions with a pretrained video backbone~\citep{dreamzero}. UVA learns a joint video-action latent but decodes the modalities separately, allowing action inference without video generation~\citep{uva}, whereas Cosmos Policy encodes actions and future states as latent frames of a video model~\citep{cosmospolicy}. Their different inference paths motivate studying how world prediction communicates with action generation.

\paragraph{Evaluating Action-Relevant World Models.}
FID and FVD evaluate distributional image and video quality~\citep{fid,fvd}, while VBench probes perceptual and temporal properties of generated videos~\citep{vbench}. These metrics do not test whether a predicted driving future follows a specified action trajectory. ACT-Bench adds that test by estimating ego motion from generated video~\citep{actbench}. Its video-based evaluation, however, does not isolate the contribution of the world representation from the rendering pipeline or relate action fidelity to planning. ReWAM compares representations within one architecture through complementary tests: IDM recovers actions from observed world states, WM is evaluated through world-action consistency in predicted latents without decoding, and WAM measures downstream planning.
\end{document}